\documentclass{article} 
\usepackage{iclr2027_conference,times}

\usepackage{amsmath,amsfonts,bm}

\def\eqref#1{equation~\ref{#1}}

\def\1{\bm{1}}

\DeclareMathAlphabet{\mathsfit}{\encodingdefault}{\sfdefault}{m}{sl}
\SetMathAlphabet{\mathsfit}{bold}{\encodingdefault}{\sfdefault}{bx}{n}

\usepackage{hyperref}
\usepackage{url}

\usepackage{booktabs}
\usepackage{multirow}
\usepackage{graphicx}
\usepackage{booktabs}
\usepackage{multirow}
\usepackage{wrapfig}
\usepackage{graphicx}
\usepackage{tabularx}
\usepackage{needspace}
\usepackage[most]{tcolorbox}
\usepackage{enumitem}
\usepackage{algorithm}
\usepackage{algpseudocode}
\usepackage{float}
\usepackage{amssymb}
\usepackage{xcolor}
\newcommand{\revblue}[1]{\textcolor{black}{#1}}
\title{Rethinking Agent Skill Orchestration: Do we Need to Compile Skills Before Each Execution?}

\author{
    Jiayang Yu, Jialun Zhong, Lei Zou \\
    Wangxuan Institute of Computer Technology, Peking University \\
    \texttt{\{yujiayang26,zhongjl\}@stu.pku.edu.cn, zoulei@pku.edu.cn}
}

\iclrfinalcopy 
\begin{document}

\maketitle

\lhead{Preprint}


\begin{abstract}


As agent skills become widely adopted, the prevailing practice is to retrieve relevant skills for each task and orchestrate them on the fly. When an agent repeatedly solves tasks of the same type, however, recompilng skills for every instance incurs extra LLM calls and latency, and discards the memory accumulated in earlier executions. Prior work compiles skills into dependency graphs or induces reusable skills from trajectories offline, yet still leaves orchestration to test time, performed anew for each task. We observe that successful executions of the same task type follow a highly consistent composition, so composition can be done once, at induction time. Building on this observation, we propose SkillRSI, which compiles an agent's skill-guided trajectories into one prefab per task type, pairing a slotted, task-level procedure with rules verified against the trajectories. At test time, the agent only selects the matching prefab and fills in its slots. Recompiling prefab-guided trajectories forms a feedback loop for skill-level recursive self-improvement without updating the backbone model. On ALFWorld, ScienceWorld, WebShop and MedCalc-Bench, SkillRSI outperforms existing methods in all evaluation settings with DeepSeek-V3.2, while taking fewer interaction steps than the strongest baseline. Prefabs compiled by a stronger model can also be reused directly by a smaller one, demonstrating cross-model distillation and the benefit of amortizing skill composition across executions.
\end{abstract}

\section{introduction}

\begin{wrapfigure}{r}{0.5\textwidth}
    \centering
    \includegraphics[width=0.49\linewidth]{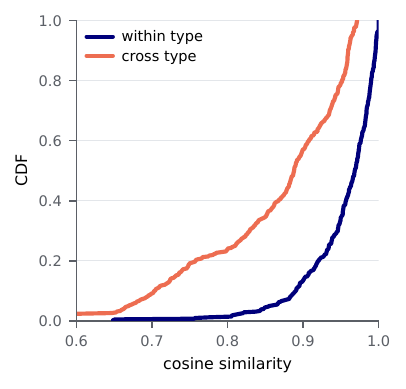}
    \hfill
    \includegraphics[width=0.49\linewidth]{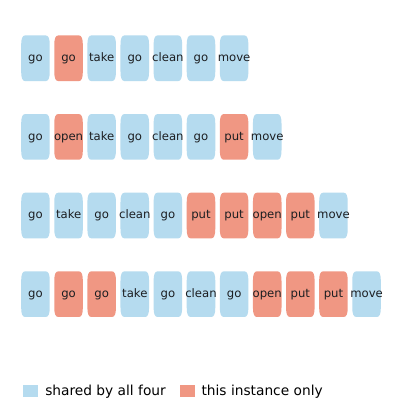}
    \caption{Skill-augmented trajectories share their structure within a task type.}
    \label{fig:observation}
\end{wrapfigure}

Agent skills have been widely applied when solving complex tasks  in interactive environments~\citep{wang2023voyager,wang2024agent,anthropic2025agentskills}. A skill packages procedural knowledge, such as how to operate a tool or how to complete a recurring subtask, into a reusable unit that the agent loads when it is needed. As the containing of skill library grows to hundreds of thousands of skills~\citep{liang2026skillnet}, existing works treat using of skill as an orchestration problem that will arise immediately for every task. Before execution, agent will retrieve candidate skills from the library, select the relevant ones and compile them into some specific forms for the task. Recent methods make this orchestration increasingly elaborate. GraSP compiles the retrieved skills into a dependency graph and repairs it during execution~\citep{xia2026grasp}, Graph-of-Skills and HiSkill retrieve dependency-aware subgraphs of a skill graph~\citep{liu2026graph,hao2026hiskill}, and other methods decode a skill sequence or synthesize a new skill for each test task~\citep{zhao2026generative,wang2026skills}.

The orchestration of each task is costly when an agent faces many instances of the same kind of task. Every execution needs retrieval, selection and compiling with additional LLM calls and end-to-end latency, although some orchestrations of earlier instances can be reused. The benefit brought by this process is also limited. When skills are evaluated in realistic settings, their gains degrade consistently and approach the no-skill baseline in the most challenging scenarios~\citep{liu2026well}. Skills written to transfer across tasks provide too little guidance for any specific task, while skills tailored to one task fail to transfer~\citep{zhang2026skillcomposer}. The agent therefore repeats similar orchestration steps for every task, and the experience gained in each execution is discarded once the task ends.

We argue that for recurring task types this orchestration does not need to be repeated. Our key observation is that the trajectories of a skill-augmented agent are highly structured within a task type. The left panel of Figure~\ref{fig:observation} compares each trajectory with its nearest neighbour. Neighbours of the same task type are far more similar than neighbours of other task types, and most same-type pairs exceed a cosine similarity of 0.9. The right panel shows where this similarity comes from. Four successful trajectories of one same task type differ in their exploratory detours and invalid attempts, yet they share one ordered sequence of successful state-changing actions. The composition that test-time orchestration rediscovers for every instance is therefore a property of the task type rather than of the individual task, and it can be extracted once from past executions and reused for all future instances of that type.

Building on this observation, we propose SkillRSI, which moves skill orchestration before test executions. SkillRSI collects the trajectories that a skill-augmented agent produces and groups them by task type. For each type, it reduces the successful trajectories to their state-changing actions, induces a procedure whose task-specific arguments become named slots, and keeps the candidate that best covers the observed action sequences. It then attaches rules that separate successful from failed trajectories, and keeps a rule only when the recorded outcomes support it. The result is a prefab, a task-level procedure that is assembled once and installed as is for every new instance. At test time, SkillRSI routes the task to its type from the task description, fills the slots of the matching prefab with the entities of the task, and hands the prefab to an unmodified ReAct agent~\citep{yao2022react}. No skill retrieval, graph construction or repair takes place during execution, and the whole library remains a flat table with one prefab per task type. Because a prefab is plain text, a prefab compiled by one model can be executed directly by another.

We evaluate SkillRSI on ALFWorld, ScienceWorld, WebShop and MedCalc-Bench~\citep{shridhar2020alfworld,wang2022scienceworld,yao2022webshop,khandekar2024medcalc} with DeepSeek-V3.2~\citep{liu2025deepseek}, Qwen3-235B and Qwen3-8B~\citep{yang2025qwen3} as backbones. Our contributions are summarized as follows.
\begin{itemize}
    \item We identify a redundancy in skill-based agents. Per-task orchestration recomputes a composition that is largely shared by all successful trajectories of a task type, and we verify this structure empirically.
    \item We propose SkillRSI, which compiles skill-augmented trajectories into one prefab per task type and reduces test-time orchestration to selecting a prefab and filling its slots.
    \item SkillRSI outperforms existing skill-based methods in almost all evaluation settings with DeepSeek-V3.2 and takes fewer interaction steps than the strongest baseline on three of the four benchmarks.
    \item Prefabs compiled by a stronger model can be reused directly by a smaller one, and controlled ablations show that the gains come mainly from selecting the right prefab, whereas test-time composition, search and repair add little.
\end{itemize}

\section{Related Work}
\label{sec:related}

\revblue{Skill libraries let agents reuse procedural knowledge, but most treat composing skills for a task as a problem solved at test time: skills are retrieved and assembled on the fly through dependency graphs~\citep{xia2026grasp,liu2026graph,hao2026hiskill}, decoded skill sequences or freshly synthesized skills~\citep{zhao2026generative,wang2026skills}, or progressive disclosure from a large repository~\citep{anthropic2025agentskills,liang2026skillnet}. Even methods that induce skills offline from past trajectories~\citep{wang2023voyager,wang2025inducing,zheng2025skillweaver,wang2024agent} still leave their composition to test time. SkillRSI instead shows that, within a task type, successful compositions agree closely enough to be fixed once and reused, removing per-task retrieval and assembly.}

\revblue{A growing body of controlled studies finds that skill gains are smaller and less reliable than method papers suggest: curated skills help but self-generated ones often do not~\citep{li2026skillsbench}, retrieval precision collapses as the library grows~\citep{jiang2026demystifying,li2026single}, and length-matched placebos reproduce much of the measured gain~\citep{huang2026llm,yang2026signal}. We adopt the same placebo control and show that SkillRSI's gain survives it and comes from selecting the right task-level composition rather than from prompt format.}

\revblue{SkillRSI's prefabs are a form of procedural memory~\citep{sumers2023cognitive}, related to verbal reflections~\citep{shinn2023reflexion}, distilled insights~\citep{zhao2024expel,fu2024autoguide}, and evolving playbooks~\citep{zhang2026agentic}, but stored once per task type rather than per task or per trajectory. This connects to a broader line questioning elaborate test-time machinery, where simpler equal-budget baselines often match complex orchestration~\citep{xia2024agentless,jwalapuram2026illusion,tran2026single}. Appendix~\ref{sec:related_work} gives an extended discussion of each line and its relation to our findings.}

\section{Preliminary}
\label{sec:preliminary}

\paragraph{Agent skills.}
Agent skills~\citep{anthropic2025agentskills,xu2026agent} package procedural knowledge into modular, file-based units that a general-purpose LLM agent loads on demand. A skill $s_i=(m_i,b_i,\mathcal{R}_i)$ consists of lightweight metadata $m_i$ that states its name and when to use it, an instruction body $b_i$ such as a \texttt{SKILL.md} file, and optional resources $\mathcal{R}_i$ such as scripts, templates and reference documents. Given a skill library $\mathcal{S}=\{s_i\}_{i=1}^{N}$, skills are consumed through \emph{progressive disclosure}. The initial context contains only the query and the metadata, $c^1=[q;m_1,\ldots,m_N]$, and the agent decides at run time which skill to load. A trajectory $\tau=(c^1,a^1,e^1,\ldots,c^T,a^T)$ then unrolls as

\begin{equation}
    \label{eq:skill_rollout}
    a^t \sim \pi_\theta(\cdot \mid c^t), \quad
    c^{t+1} = c^t \oplus a^t \oplus e^t, \quad
    e^t =
    \begin{cases}
        b_i \ \text{or} \ \rho \in \mathcal{R}_i, & \text{if } a^t = \mathtt{load}(s_i), \\
        \mathrm{Env}(a^t), & \text{otherwise},
    \end{cases}
\end{equation}
where $\oplus$ denotes context concatenation and $\mathrm{Env}(\cdot)$ returns the observation of a tool or environment action. Skills can be written by hand or learned from agent experience~\citep{wang2023voyager,zhao2024expel,xia2026skillrl}, yet their benefit depends on quality and selection~\citep{li2026skillsbench}.

\begin{figure}[th!]
    \centering
    \includegraphics[width=1.0\linewidth]{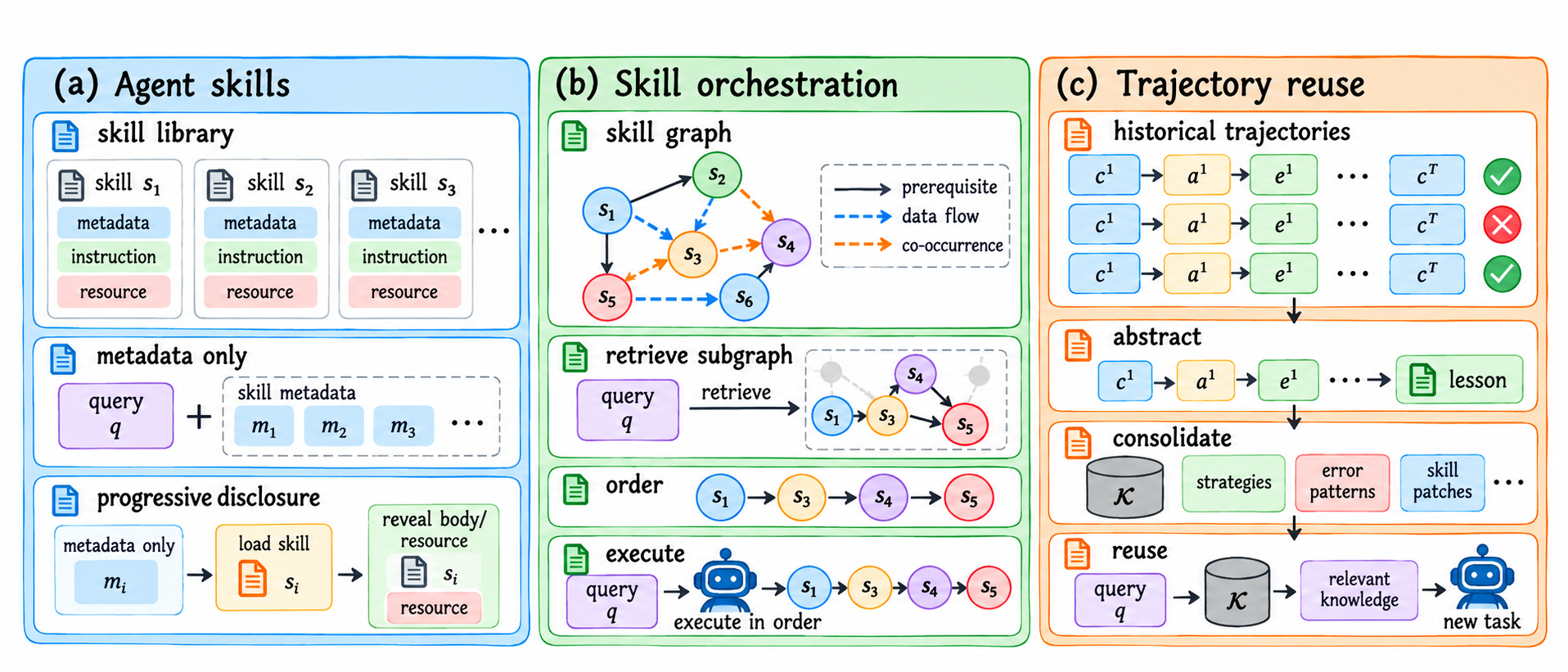}
    \caption{\textbf{Three paradigms of skill-based LLM agents.} (a) \emph{Agent skills} expose only skill metadata in context and load instructions or resources on demand. (b) \emph{Skill orchestration} organizes skills into a typed graph, retrieves a task-relevant subgraph for every query and executes it in dependency order. (c) \emph{Trajectory reuse} abstracts successful and failed trajectories into consolidated knowledge, such as skill patches or error schemata, and selects the relevant part for every new query.}
    \label{fig:preliminary}
\end{figure}

\paragraph{Skill orchestration.}
Skill orchestration methods~\citep{li2026skillgraph,hao2026hiskill,xia2026grasp,liu2026graph} organize the library into a skill graph $\mathcal{G}=(\mathcal{V},\mathcal{E})$, whose nodes are skills and whose typed edges encode relations such as prerequisite, data flow and co-occurrence, as shown in Figure~\ref{fig:preliminary}(b). Given a query $q$, the agent retrieves a task-relevant subgraph, orders it and executes the skills accordingly,
\begin{equation}
    \label{eq:orchestration}
    \mathcal{G}_q = \mathrm{Retrieve}(\mathcal{G}, q), \qquad
    (v_1, \ldots, v_K) = \mathrm{Order}(\mathcal{G}_q), \qquad
    a^t \sim \pi_\theta\big(\cdot \mid c^t, \mathcal{G}_q, v_k\big),
\end{equation}
where $\mathrm{Order}(\cdot)$ is typically a topological sort and $v_k$ is the currently active skill. These methods differ in how the graph is built and adapted, but all of them recompute $\mathrm{Retrieve}$ and $\mathrm{Order}$ for every query.

\paragraph{Trajectory reuse.}
Another line treats historical trajectories as a source of transferable knowledge~\citep{shinn2023reflexion,zhao2024expel,wang2024agent,yu2025correct}. Given trajectories $\mathcal{T}=\{\tau_j\}_{j=1}^{M}$ with outcomes $r(\tau_j)\in[0,1]$, these methods abstract lessons from individual trajectories, consolidate them into a knowledge store $\mathcal{K}$ and select the relevant part for each query, as shown in Figure~\ref{fig:preliminary}(c),
\begin{equation}
    \label{eq:traj_reuse}
    \mathcal{K} = \mathrm{Consolidate}\Big(\big\{\mathrm{Abstract}\big(\tau_j, r(\tau_j)\big)\big\}_{j=1}^{M}\Big), \qquad
    a^t \sim \pi_\theta\big(\cdot \mid c^t, \mathrm{Select}(\mathcal{K}, q)\big).
\end{equation}
In both paradigms, the pieces that serve a query are assembled for that query at test time, and the composition that the agent actually realized on a task type is never stored as a unit. SkillRSI stores exactly this composition, once for each task type.

\section{SkillRSI}
\label{sec:method}

\begin{figure}[t]
    \centering
    \includegraphics[width=\linewidth]{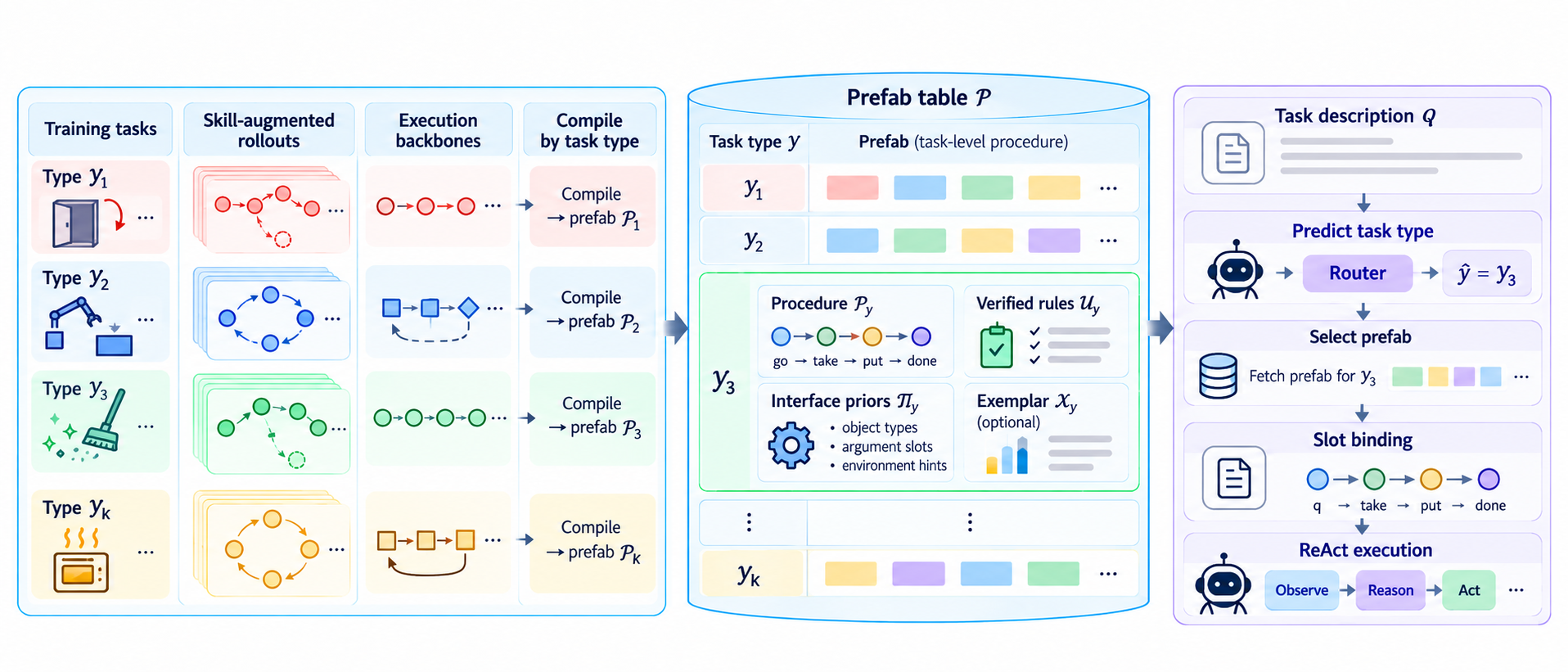}
    \caption{\textbf{Overview of SkillRSI.} \textbf{Left.} A skill-augmented agent solves training tasks, and each trajectory is reduced to an execution backbone of state-changing actions. \textbf{Middle.} The backbones of one task type are compiled into a prefab that pairs a slotted procedure with outcome-verified rules, interface priors and an optional exemplar. \textbf{Right.} At test time, a router selects one prefab, its slots are bound from the task description, and an unmodified ReAct agent executes it.}
    \label{fig:framework}
\end{figure}

SkillRSI moves skill orchestration from test time to before test time. Figure~\ref{fig:framework} gives an overview. Given training tasks with task types, SkillRSI first runs a skill-augmented agent and extracts from each trajectory the composition of actions that the agent actually realized (\S\ref{sec:extraction}). Before any test task is seen, it then compiles the trajectories of each task type into a prefab, a slotted task-level procedure accompanied by verified rules and interface statistics, and stores all prefabs in a flat table (\S\ref{sec:compilation}). At test time, the agent selects the prefab of the predicted task type, fills its slots and executes it without any further retrieval or composition (\S\ref{sec:inference}).

\subsection{Skill-Augmented Trajectory Extraction}
\label{sec:extraction}

\paragraph{Collecting trajectories.}
Let $\mathcal{D}=\{(q_j,y_j)\}_{j=1}^{M}$ be a set of training tasks, where $q_j$ is the task description visible to the agent and $y_j\in\mathcal{Y}$ is its task type. The task type is used only for compilation. It is read from benchmark metadata in our main experiments, and Appendix~\ref{app:clusters} shows that clusters of the task descriptions perform comparably. We run the skill-augmented agent of Eq.~(\ref{eq:skill_rollout}) on every training task and record its trajectory $\tau_j$ together with the normalized outcome $r_j=r(\tau_j)\in[0,1]$ returned by the environment. A trajectory is successful when $r_j\geq\gamma$. When the number of successful trajectories for a certain task type is insufficient, additional rollouts are sampled on its failed tasks and only newly verified successes are added. The pool $\mathcal{T}_y=\{\tau_j \mid y_j=y\}$ keeps both successes and failures, ensuring that information can be obtained from both sides.

\paragraph{Execution backbones.}
A skill-augmented trajectory mixes steps that load skills, steps that inspect the environment or fail, and steps that change the state of the environment. Only the last kind records the composition that the agent realized after reading its skills, so we reduce every trajectory to an \emph{execution backbone}. Let $\mathcal{A}_{\mathrm{c}}$ be the set of state-changing action types and $\mathcal{A}_{\mathrm{n}}$ the set of navigation action types of an environment, both read from its action grammar. A step $a^t$ is kept if it is valid and $a^t\in\mathcal{A}_{\mathrm{c}}$, or if it is a valid navigation action followed within four steps by a kept state-changing action. Every maximal run of dropped steps is replaced by a single \texttt{explore} marker, adjacent duplicates are merged, and trailing markers are removed. We write $\beta(\tau)$ for the resulting backbone and $v(\cdot)$ for the sequence of action types of a backbone or a procedure, and $v_{\mathrm{c}}(\tau)$ for the sequence of valid state-changing action types of a trajectory. Skill-loading steps never enter $\beta(\tau)$, so the knowledge contributed by the loaded skills appears in the backbone only through the actions it caused.

\paragraph{Consistency within a task type.}
The successful trajectories of one task type are highly consistent, which is the observation behind Figure~\ref{fig:observation}. We quantify it by the agreement

\begin{equation}
  \label{eq:agreement}
  \mathrm{Agr}(y)
  = \frac{2}{|\mathcal{T}^{+}_y|\bigl(|\mathcal{T}^{+}_y|-1\bigr)}
    \sum_{\tau<\tau'\in\mathcal{T}^{+}_y}
    \mathrm{F1}_{\mathrm{LCS}}
    \bigl(v_{\mathrm{c}}(\tau),v_{\mathrm{c}}(\tau')\bigr),
  \qquad
  \mathrm{F1}_{\mathrm{LCS}}(u,w)
  = \frac{2\,|\mathrm{LCS}(u,w)|}{|u|+|w|},
\end{equation}
where $\mathcal{T}^{+}_y\subseteq\mathcal{T}_y$ is the set of successful trajectories of type $y$ and $\mathrm{LCS}$ is the longest common subsequence. A high agreement means that the successful trajectories of a task type follow one ordered composition, which a single procedure can express.

\subsection{Prefab Compilation}
\label{sec:compilation}

For every task type $y$, SkillRSI compiles its trajectories into a prefab

\begin{equation}
    \label{eq:prefab}
    \mathcal{P}_y=\big(P_y,\ \mathcal{U}_y,\ \Pi_y,\ X_y\big),
\end{equation}
where $P_y$ is a slotted procedure, $\mathcal{U}_y$ a set of verified rules, $\Pi_y$ a set of interface statistics and $X_y$ an optional exemplar. All prefabs form a flat table $\mathcal{L}=\{(y,\mathcal{P}_y)\}_{y\in\mathcal{Y}}$ with one entry per task type and no edges between entries.

\paragraph{Procedure compilation.}
From the backbones of $\mathcal{T}^{+}_y$ we take a set $\mathcal{B}_y$ of multi distinct backbones, preferring those with the fewest state-changing actions so that detours which happened to succeed do not enter the procedure. An LLM receives these backbones and the action grammar and writes a numbered procedure with a maximum number of steps. Each step is one action in the exact syntax observed in the backbones, arguments that vary across backbones become named slots such as \texttt{\{target\}}, and a repeated action becomes one step with an observable stopping condition. The LLM writes three candidates, one greedy and two sampled, and we keep the candidate that best covers the observed compositions,

\begin{equation}
    \label{eq:coverage}
    P_y=\arg\max_{P\in\{P^{(1)},P^{(2)},P^{(3)}\}}\ \frac{1}{|\mathcal{B}_y|}\sum_{b\in\mathcal{B}_y}\mathrm{F1}_{\mathrm{LCS}}\big(v(P),v(b)\big).
\end{equation}
This mechanical selection penalizes a candidate that omits an observed phase or invents actions that no successful trajectory took.

\paragraph{Outcome-verified rules.}
A procedure describes the common path but not the conditions that separate success from failure. Then a proposer agent reads balanced samples of successful and failed trajectories of type $y$, together with aggregate statistics of both groups, and writes some imperative rules that are checkable from actions and observations. A separate judge labels a larger balanced sample of trajectories as following, violating or not applicable for each rule. With $n_u^{+}$ and $n_u^{-}$ the numbers of trajectories that follow and violate rule $u$ and $\bar r_u^{+}$ and $\bar r_u^{-}$ their mean outcomes, the rule is kept only if

\begin{equation}
\label{eq}
n_u^{+}\geq n_{\min},\qquad
n_u^{-}\geq n_{\min},\qquad
\bar r_u^{+}-\bar r_u^{-}\geq \Delta_{\min}.
\end{equation}
Rules proposed for the whole benchmark are verified in the same way and shared by all prefabs.

\paragraph{Interface statistics and exemplar.}
$\Pi_y$ records, where the environment exposes locations, where successful trajectories of type $y$ found the objects they used and, for environments with an explicit terminal action, how many steps successful trajectories took before issuing it. The step statistic is added to the prefab only when at least a quarter of the failed trajectories exhausted the step budget without terminating. A prefab whose procedure is weakly supported, with insufficient number of successful trajectories or a coverage below threshold in Eq.~(\ref{eq:coverage}), additionally carries as $X_y$ the backbone of the successful training task of type $y$ whose description is most similar to the test task.

\paragraph{Verified refinement.}
The trajectories of the agent can miss a step that the agent never discovered. For task types whose prefab still leaves failures on training tasks, SkillRSI therefore proposes revised procedures from the failed trajectories and the gold labels of the same training tasks. Each candidate is executed by the agent on held-out training tasks of the type, and it replaces the current procedure only if its verified reward is strictly higher. For the few types whose training trajectories almost never succeed, the procedure is written from the gold labels directly and verified in the same way. The refinement touches only training tasks and happens once, before any test task is seen.

\subsection{Inference with Prefabs}
\label{sec:inference}

\paragraph{Prefab selection.}
At test time the task type is unknown. SkillRSI fits a router $g$ on the training pairs $(q_j,y_j)$ as a TF-IDF centroid classifier over the task descriptions, and selects the prefab of the predicted type $\hat y=g(q)$. 

\paragraph{Slot binding.}
The slots of $P_{\hat y}$ are filled by a single LLM call that reads the task description and the role description of every slot. A value is accepted only if it is a span of at most four words copied verbatim from $q$. Otherwise the slot keeps its role description and the agent resolves it during execution. We write $\mathcal{P}_{\hat y}(q)$ for the rendered prefab, which contains the bound procedure, the rules of $\mathcal{U}_{\hat y}$ and the shared rules, the statistics of $\Pi_{\hat y}$ and the exemplar when present.

\paragraph{Execution.}
The rendered prefab is placed in the initial context and an unmodified ReAct agent~\citep{yao2022react} acts as usual,

\begin{equation}
    \label{eq:prefab_rollout}
    c^1=\big[q;\ \mathcal{P}_{g(q)}(q)\big],\qquad a^t\sim\pi_\theta(\cdot\mid c^t),\qquad c^{t+1}=c^t\oplus a^t\oplus\mathrm{Env}(a^t).
\end{equation}
Compared with Eq.~(\ref{eq:skill_rollout}), no skill is loaded during execution. Compared with Eq.~(\ref{eq:orchestration}) and Eq.~(\ref{eq:traj_reuse}), the per-query $\mathrm{Retrieve}$, $\mathrm{Order}$ and $\mathrm{Select}$ are replaced by one classification and one slot-binding call, and no graph is traversed or repaired. The procedure guides rather than constrains the agent, which still reads every observation and may deviate when the environment requires it.

\section{Experiments}
\label{sec:experiments}

\subsection{Experimental Setup}
\label{sec:exp_setup}

\paragraph{Benchmarks.}
We use ALFWorld~\citep{shridhar2020alfworld} for household manipulation, ScienceWorld~\citep{wang2022scienceworld} for science experiments, WebShop~\citep{yao2022webshop} for product search and MedCalc-Bench~\citep{khandekar2024medcalc} for clinical calculation, which differ in action space, horizon and reliance on external knowledge. We report the official seen and unseen splits of ALFWorld and ScienceWorld and the official test splits of WebShop and MedCalc-Bench. The score R is the success rate on ALFWorld, the average reward on ScienceWorld and WebShop, and the accuracy on MedCalc-Bench, all scaled to 100. S is the average number of interaction steps. Prefabs are compiled from the training splits only.

\paragraph{Baselines.}
We compare with three groups of methods. ReAct~\citep{yao2022react} acts without external knowledge. Reflexion~\citep{shinn2023reflexion} and ExpeL~\citep{zhao2024expel} reuse experience through verbal reflections and extracted insights. ReAct+Skills appends skill documents retrieved from the SkillNet repository to the ReAct context, SkillNet~\citep{liang2026skillnet} runs its released pipeline that retrieves skills and synthesizes a controller for each task, and GraSP~\citep{xia2026grasp} compiles the retrieved skills into a per-task dependency graph with verification and local repair.

\paragraph{Implementation.}
We use DeepSeek-V3.2~\citep{liu2025deepseek}, Qwen3-235B and Qwen3-8B~\citep{yang2025qwen3} as backbones. Unless stated otherwise, the same model collects trajectories, compiles prefabs and executes them. Skill-augmented trajectories are collected by running ReAct+Skills on the training instances. All methods share the environment harness, the decoding temperature of zero and a budget of 30 interaction steps. Analyses in \S\ref{sec:exp_source} and \S\ref{sec:exp_scale} use DeepSeek-V3.2 on selection pools drawn from the training distribution and disjoint from the mining instances, where the run-to-run spread is very low on ALFWorld, ScienceWorld, WebShop and MedCalc-Bench(Appendix~\ref{app:variance}).

\subsection{Main Results}
\label{sec:exp_main}

\begin{table*}[t]
\centering
\resizebox{\textwidth}{!}{%
\begin{tabular}{lcccccccccccc}
\toprule
\multirow{3}{*}{Method}
& \multicolumn{4}{c}{ALFWorld}
& \multicolumn{2}{c}{WebShop}
& \multicolumn{4}{c}{ScienceWorld}
& \multicolumn{2}{c}{MedCalc} \\

\cmidrule(lr){2-5}
\cmidrule(lr){6-7}
\cmidrule(lr){8-11}
\cmidrule(lr){12-13}

& \multicolumn{2}{c}{Seen}
& \multicolumn{2}{c}{Unseen}
& \multicolumn{2}{c}{Seen}
& \multicolumn{2}{c}{Seen}
& \multicolumn{2}{c}{Unseen}
& \multicolumn{2}{c}{Seen} \\

\cmidrule(lr){2-3}
\cmidrule(lr){4-5}
\cmidrule(lr){6-7}
\cmidrule(lr){8-9}
\cmidrule(lr){10-11}
\cmidrule(lr){12-13}

& R$\uparrow$ & S$\downarrow$
& R$\uparrow$ & S$\downarrow$
& R$\uparrow$ & S$\downarrow$
& R$\uparrow$ & S$\downarrow$
& R$\uparrow$ & S$\downarrow$
& R$\uparrow$ & S$\downarrow$ \\

\midrule

\multicolumn{13}{c}{\textbf{DeepSeek V3.2}} \\
\midrule

ReAct
& 68.6 & 19.1
& 65.7 & 19.5
& 29.7 & 24.8
& 71.8 & 17.5
& 70.0 & 19.0
& 76.5 & 2.9 \\

Reflexion
& 70.1 & 18.2
& 73.6 & 18.0
& 35.3 & 22.4
& 72.4 & 16.3
& 67.8 & 17.9
& 85.8 & 2.8 \\

ExpeL
& 67.9 & 18.9
& 76.1 & 17.4
& 29.2 & 24.0
& 74.9 & 16.0
& 74.1 & 17.5
& 80.5 & 2.4 \\

ReAct + Skills
& 62.9 & 20.6
& 56.0 & 21.7
& 36.5 & 23.0
& 84.3 & 15.9
& 78.9 & 17.2
& 91.4 & 3.1 \\

SkillNet
& 92.9 & 12.0
& 89.6 & 13.0
& 44.7 & 21.5
& 75.6 & 15.4
& 73.2 & 17.1
& 82.4 & 4.1 \\

GraSP
& 80.6 & 14.5
& 83.6 & 14.8
& 46.2 & 17.8
& 84.9 & 11.9
& 81.3 & 12.5
& 78.7 & 4.3 \\

SkillRSI
& 98.6 & 9.1
& 94.0 & 10.9
& 61.7 & 17.4
& 86.3 & 13.9
& 79.4 & 15.5
& 91.9 & 2.8 \\

\midrule

\multicolumn{13}{c}{\textbf{Qwen3-235B}} \\
\midrule

ReAct
& 55.4 & 20.5
& 53.8 & 21.0
& 28.6 & 22.4
& 54.8 & 19.6
& 50.6 & 20.8
& 66.6 & 2.5 \\

Reflexion
& 61.8 & 19.0
& 60.2 & 19.5
& 32.4 & 20.6
& 63.6 & 17.7
& 59.4 & 18.9
& 76.8 & 2.5 \\

ExpeL
& 63.2 & 18.2
& 62.4 & 17.8
& 30.8 & 19.2
& 69.4 & 15.3
& 63.8 & 16.2
& 69.9 & 2.3 \\

ReAct + Skills
& 68.9 & 17.3
& 69.4 & 16.8
& 37.1 & 18.7
& 73.0 & 14.9
& 67.6 & 15.8
& 89.5 & 3.6 \\

SkillNet
& 61.4 & 17.9
& 57.5 & 19.8
& 23.6 & 19.6
& 76.3 & 15.2
& 72.5 & 15.3
& 74.1 & 4.3 \\

GraSP
& 77.9 & 14.7
& 82.8 & 13.9
& 42.3 & 18.2
& 74.5 & 14.8
& 69.6 & 15.8
& 68.5 & 4.2 \\

SkillRSI
& 89.3 & 10.8
& 90.3 & 11.5
& 60.3 & 10.5
& 86.0 & 14.0
& 82.0 & 15.9
& 91.8 & 3.0 \\
\midrule

\multicolumn{13}{c}{\textbf{Qwen3-8B}} \\
\midrule

ReAct
& 47.1 & 22.5
& 37.3 & 24.4
& 15.1 & 23.2
& 39.4 & 19.2
& 35.9 & 20.6
& 48.2 & 1.9 \\

Reflexion
& 41.5 & 21.1
& 36.4 & 21.8
& 17.0 & 10.3
& 34.2 & 19.8
& 38.3 & 20.1
& 59.5 & 1.9 \\

ExpeL
& 39.2 & 18.6
& 42.9 & 18.1
& 23.7 & 9.7
& 39.6 & 17.4
& 40.5 & 17.8
& 53.3 & 1.8 \\

ReAct + Skills
& 41.3 & 24.2
& 31.8 & 26.0
& 20.6 & 20.0
& 76.3 & 14.8
& 69.1 & 14.7
& 85.5 & 3.2 \\

SkillNet
& 56.8 & 19.1
& 61.2 & 19.7
& 16.1 & 22.0
& 58.9 & 15.8
& 51.9 & 18.4
& 72.8 & 2.0 \\

GraSP
& 54.2 & 10.9
& 59.1 & 7.7
& 28.4 & 8.6
& 31.4 & 19.1
& 32.2 & 19.6
& 61.5 & 3.6 \\

SkillRSI
& 81.4 & 12.9
& 79.9 & 13.7
& 38.9 & 11.6
& 76.8 & 15.1
& 71.3 & 16.6
& 85.6 & 2.0 \\
\bottomrule
\end{tabular}%
}

\caption{Performance comparison across ALFWorld, WebShop, ScienceWorld, and MedCalc-Bench using different backbone models.}
\label{tab:main_results}
\end{table*}

Table~\ref{tab:main_results} reports the results. \textbf{SkillRSI achieves the best score in almost all settings.} Averaged over the six settings, it scores 85.3, 83.3 and 72.3 with DeepSeek-V3.2, Qwen3-235B and Qwen3-8B, which exceeds the strongest baseline of each backbone by 8.9, 14.0 and 18.2 points and ReAct by 21.6, 31.7 and 35.1 points. The largest margins appear on WebShop and ALFWorld, where the tasks of one type share a long and stable composition. The only exception is the unseen split of ScienceWorld with DeepSeek-V3.2, where GraSP scores 81.3 against 79.4.

\textbf{Per-task orchestration is inconsistent across benchmarks.} SkillNet is the strongest baseline on ALFWorld with DeepSeek-V3.2 but trails ReAct+Skills by 8.7 points on ScienceWorld seen, GraSP is strong on ScienceWorld but falls to 78.7 on MedCalc-Bench, and ReAct+Skills scores below plain ReAct on ALFWorld with DeepSeek-V3.2 and Qwen3-8B. SkillRSI ranks first or second in every setting, because a prefab carries the composition that worked for the task type instead of a composition assembled from generic skills for each task.

\textbf{Prefabs also shorten execution.} SkillRSI takes fewer steps than the strongest baseline of the same setting in 12 of the 18 settings, and 9\% fewer steps on average. On ALFWorld the reduction ranges from 16\% to 32\%. At test time, SkillRSI adds one routing decision and one slot-binding call to a ReAct episode, whereas SkillNet and GraSP retrieve skills and synthesize a controller or a dependency graph for every task.

\subsection{\revblue{Comparison with Other Trajectory Reuse Methods}}

\revblue{
We compare SkillRSI with GraSP~\citep{xia2026grasp}, SkillWeaver~\citep{zheng2025skillweaver}, APC~\citep{zhang2025apc},
and AWM~\citep{wang2024agent}. All five methods build their reusable artifacts from the same collected skill-augmented trajectories and use DeepSeek-V3.2 as the backbone.
}

\revblue{
GraSP uses trajectory-derived experience memory to retrieve skills
and compile a task-specific dependency graph on the fly. SkillWeaver synthesizes reusable executable skill APIs, while AWM induces workflow subroutines that guide subsequent actions. APC extracts reusable plan templates and adapts them to the current task context. SkillRSI compiles the skill-induced action composition across trajectories of each task type into one slotted prefab, reducing test-time orchestration.
}

\revblue{
Table~\ref{tab:workflow_reuse} shows that SkillRSI achieves the
highest reward in five of the six settings. Averaged over all six
settings, its reward exceeds the strongest baseline, SkillWeaver, by 3.6 points. These results demonstrate the effectiveness of compiling shared trajectory evidence into task-type-level prefabs.
}

\begin{table*}[t]
\centering
\color{black}
\small
\setlength{\tabcolsep}{4pt}
\resizebox{\linewidth}{!}{%
\begin{tabular}{lcccccccccccc}
\toprule
\multirow{3}{*}{Method}
& \multicolumn{4}{c}{ALFWorld}
& \multicolumn{2}{c}{WebShop}
& \multicolumn{4}{c}{ScienceWorld}
& \multicolumn{2}{c}{MedCalc} \\
\cmidrule(lr){2-5}\cmidrule(lr){6-7}\cmidrule(lr){8-11}\cmidrule(lr){12-13}
& \multicolumn{2}{c}{Seen} & \multicolumn{2}{c}{Unseen}
& \multicolumn{2}{c}{Seen} & \multicolumn{2}{c}{Seen}
& \multicolumn{2}{c}{Unseen} & \multicolumn{2}{c}{Seen} \\
\cmidrule(lr){2-3}\cmidrule(lr){4-5}\cmidrule(lr){6-7}\cmidrule(lr){8-9}\cmidrule(lr){10-11}\cmidrule(lr){12-13}
& R$\uparrow$ & S$\downarrow$ & R$\uparrow$ & S$\downarrow$
& R$\uparrow$ & S$\downarrow$ & R$\uparrow$ & S$\downarrow$
& R$\uparrow$ & S$\downarrow$ & R$\uparrow$ & S$\downarrow$ \\
\midrule
GraSP & 80.6 & 14.5 & 83.6 & 14.8 & 46.2 & 17.8 & 84.9 & 11.9 & 81.3 & 12.5 & 78.7 & 4.3 \\
SkillWeaver & 84.3 & 13.8 & 91.0 & 12.3 & 59.3 & 16.4 & 85.0 & 12.1 & 81.7 & 12.7 & 89.2 & 2.2 \\
APC & 76.7 & 15.3 & 88.9 & 13.2 & 50.8 & 19.7 & 71.7 & 17.5 & 72.5 & 16.1 & 88.9 & 2.3 \\
AWM & 83.6 & 15.0 & 91.0 & 12.9 & 49.4 & 20.4 & 84.6 & 12.5 & 82.4 & 14.0 & 89.6 & 2.3 \\
SkillRSI & 98.6 & 9.1 & 94.0 & 10.9 & 61.7 & 17.4 & 86.3 & 13.9 & 79.4 & 15.5 & 91.9 & 2.8 \\
\bottomrule
\end{tabular}%
}
\caption{\revblue{Comparison with trajectory reuse methods under a shared-trajectory protocol.}}
\label{tab:workflow_reuse}
\end{table*}

\subsection{Reusing Prefabs across Models and Trajectory Sources}
\label{sec:exp_reuse}

\begin{figure}[t]
    \centering
    \includegraphics[width=\linewidth]{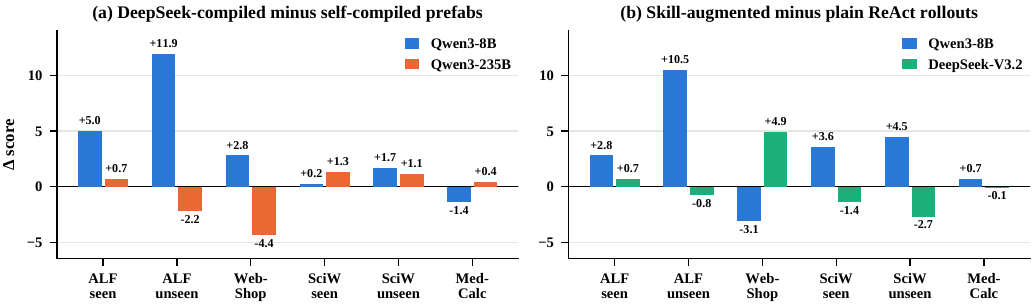}
    \caption{\textbf{Reusability of prefabs.} (a) Score of prefabs compiled by DeepSeek-V3.2 minus the score of prefabs compiled by the executing model itself. (b) Score of prefabs compiled from skill-augmented trajectories minus the score of prefabs compiled from plain ReAct trajectories.}
    \label{fig:reuse}
\end{figure}

\textbf{A prefab compiled by a strong model transfers to smaller models.} Because a prefab is plain text, we give the prefabs compiled by DeepSeek-V3.2 to the two Qwen3 models without any change. Figure~\ref{fig:reuse}(a) shows that Qwen3-8B improves in five of six settings, by 3.4 points on average and by 11.9 points on ALFWorld unseen, which exceeds what it achieves with prefabs compiled from its own trajectories. Qwen3-235B, whose own prefabs are already strong, changes by $-$0.5 points on average.

\textbf{Skill-augmented trajectories exhibit more pronounced performance improvements for weaker models.} Figure~\ref{fig:reuse}(b) compares prefabs compiled from the trajectories of ReAct+Skills with prefabs compiled from plain ReAct. For Qwen3-8B, skill-augmented trajectories improve almost all settings and the average by 3.2 points, with 10.5 points on ALFWorld unseen. For DeepSeek-V3.2 the two sources differ by 0.1 points on average. Skills help most when the model cannot discover the right composition on its own, and SkillRSI turns this help into a prefab that no longer needs the skills at test time.

\subsection{Where Does the Gain Come from?}
\label{sec:exp_source}

\begin{figure}[t]
    \centering
    \includegraphics[width=\linewidth]{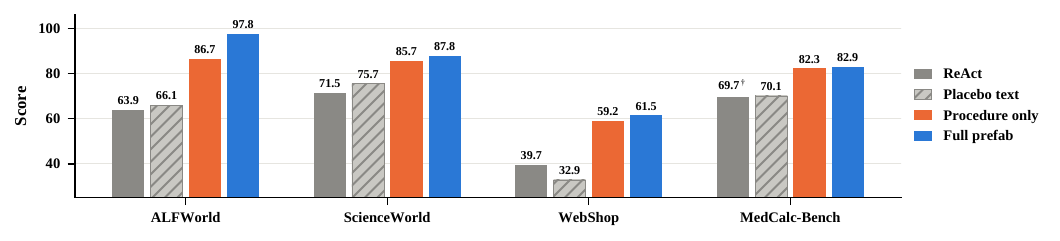}
    \caption{\textbf{Content against form} on the selection pools. The placebo matches the length, headings and numbered steps of a prefab but contains no information about the environment. $\dagger$ ReAct on MedCalc-Bench is measured on a separate held-out pool.}
    \label{fig:placebo}
\end{figure}

\begin{table}[t]
  \centering
  \caption{\textbf{Removing or replacing one component} of the full prefab on the selection pools.
  Each column reports reward / average environment steps after the named change.}
  \label{tab:leaveoneout}
  \small
  \setlength{\tabcolsep}{5pt}
  \resizebox{\linewidth}{!}{%
  \begin{tabular}{lcccccccc}
  \toprule
  & Full prefab & Wrong type & One global & $-$Priors & $-$Procedure & Shuffled order & $-$Exemplar & $-$Rules \\
  \midrule
  ALFWorld & \textbf{97.8}/\textbf{9.2} & 81.1/14.9 & 92.2/11.9 & 92.8/11.0 & 95.0/9.6 & 95.6/9.7 & 97.2/9.3 & 98.3/9.3 \\
  ScienceWorld & \textbf{87.8}/\textbf{13.1} & 75.0/16.8 & 72.4/17.2 & 87.2/13.2 & 85.7/15.4 & 85.5/13.6 & 86.7/13.1 & 88.6/13.5 \\
  \bottomrule
    \end{tabular}%
    }
\end{table}

\textbf{The gain comes from what a prefab says, not from its format.} We replace the prefab with a placebo of the same length, heading structure and number of steps, whose steps give generic advice such as reading the task carefully. Figure~\ref{fig:placebo} shows that the placebo changes ReAct by $+$2.2, $+$4.2 and $-$6.8 points on ALFWorld, ScienceWorld and WebShop, while the induced procedure alone exceeds the placebo by 20.6, 10.0, 26.3 and 12.2 points on the four benchmarks. The format is thus a small and inconsistent effect, and it even hurts on WebShop, where the real procedure must first recover this loss.

\textbf{Selecting the right prefab matters more than any text inside it.} Table~\ref{tab:leaveoneout} removes or replaces one component at a time. Routing a task to the prefab of another type costs 16.7 and 12.8 points, and serving one global prefab to all types costs 15.5 points on ScienceWorld, where the types differ most. Both losses exceed the combined effect of removing the procedure, the interface priors, the exemplar and the rules. Within the prefab, the procedure and its order matter. Shuffling the steps costs as much as removing them on ScienceWorld, so the prefab conveys an ordered composition rather than a bag of useful actions. Interface priors help where objects must be searched for, as in ALFWorld. The exemplar is attached to only 0 of 180 and 4 of 94 instances, and removing the verified rules changes the score within the run-to-run spread, so neither is a source of the gain.

\subsection{Scaling the Flat Table}
\label{sec:exp_scale}

\begin{wrapfigure}{r}{0.5\linewidth}
    \centering
    \includegraphics[width=\linewidth]{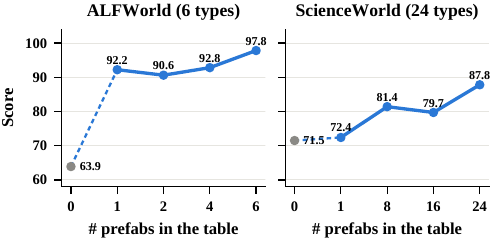}
    \caption{\textbf{Size of the prefab table.} Types are removed from the table while the evaluation set is fixed, so tasks of a removed type borrow another prefab. Zero prefabs is ReAct and one prefab is a single global prefab.}
    \label{fig:library}
\end{wrapfigure}

Graph-based methods motivate their structure by the difficulty of large skill sets. We therefore remove task types from the table while keeping the evaluation set fixed, so that tasks of a removed type must borrow the prefab of another type. \textbf{The flat table does not degrade as it grows.} Figure~\ref{fig:library} shows that the score rises with the number of prefabs, with dips of at most 1.7 points, and peaks with the full table on both benchmarks. On ScienceWorld, whose 24 types differ widely, a single global prefab is no better than ReAct, and the full table adds 15.4 points on top of it. On ALFWorld, whose six types share one skeleton, a single prefab already recovers most of the gain, yet the full table still adds 5.6 points.

\subsection{Iterating on Prefab-Augmented Trajectories}
\label{sec:exp_iter}

We replay the compiled prefabs on the training instances and compile a second round of prefabs from these prefab-augmented trajectories. On ScienceWorld with DeepSeek-V3.2, the second round raises the score from 86.3 to 89.0 on the seen split and from 79.4 to 84.4 on the unseen split. As shown in Figure~\ref{fig:iteration}, the second round either refines the existing procedure or replaces it when the original composition is wrong.

\section{Conclusion}
\label{sec:conclusion}

This paper questions a default of skill-based agents, namely that skills must be retrieved and orchestrated anew for every task. We observed that the trajectories of a skill-augmented agent share one composition within a task type, and we proposed SkillRSI, which compiles these trajectories once into a prefab for each task type and reduces test-time orchestration to selecting a prefab and filling its slots. Across four benchmarks and three backbones, SkillRSI achieves the best score in 17 of 18 settings with fewer interaction steps in most of them, its prefabs transfer from a strong model to a small one, and controlled analyses attribute the gain to selecting the right prefab rather than to the format of the prompt or to the machinery around it. SkillRSI relies on recurring task types whose successful executions agree on one composition. When a type mixes incompatible procedures, or when a long horizon branches in ways that no single procedure covers, per-task orchestration may still earn its cost, and identifying this regime from training trajectories alone is a natural direction for future work.

\providecommand{\ours}{\textsc{SkillRSI}}

\section*{Use of Large Language Models}

Large language models (LLMs) were used to assist with manuscript preparation, primarily for language polishing, grammatical correction, and improving the clarity and readability of the text. All scientific content, including the research design, methodology, experiments, analysis, and conclusions, was developed and verified by the authors. The authors reviewed and revised all LLM-assisted content and take full responsibility for the final manuscript.

\bibliography{iclr2027_conference}
\bibliographystyle{iclr2027_conference}

\appendix

\section{Related Work}
\label{sec:related_work}

\paragraph{Skill libraries and where composition happens.}
Early skill libraries induce reusable procedures from an agent's own experience and expose them for reuse: Voyager accumulates executable code skills in Minecraft~\citep{wang2023voyager}; ASI and SkillWeaver induce verified programmatic skills for web agents~\citep{wang2025inducing,zheng2025skillweaver}; Skill Set Optimization extracts text skills from high-reward sub-trajectories~\citep{nottingham2024skill}; and Agent Workflow Memory (AWM) induces text workflows offline or online and places all workflows induced for a website into the agent's memory~\citep{wang2024agent}. Agent Skills packages procedures as \texttt{SKILL.md} folders from which the model selects by description~\citep{anthropic2025agentskills}; see \citet{jiang2026sok,xu2026agent} for surveys. A recent line of work moves the assembly of skills to test time. GraSP retrieves skills for each task, compiles them into a DAG with typed precondition--effect edges, verifies each node during execution and repairs failures locally~\citep{xia2026grasp}; Graph of Skills and HiSkill retrieve a dependency-aware sub-graph per task~\citep{liu2026graph,hao2026hiskill}; SkillLens mixes skill granularities and lets a verifier accept, decompose or rewrite each piece per task~\citep{miao2026skilllens}; SkillComposer decodes which skills to use and in what order~\citep{zhao2026generative}; and SkillTTA writes a fresh skill for every test task from retrieved training trajectories~\citep{wang2026skills}. In domain-specific applications, RareDASH instantiates predefined DAG workflows to coordinate specialized agents for different clinical scenarios~\citep{zhong2026raredash}. SkillNet provides the large curated repository such pipelines draw from~\citep{liang2026skillnet}, and another line trains the skill library jointly with the policy by reinforcement learning~\citep{xia2026skillrl,li2026skillgraph,shi2026skill1,feng2026coskill}. Concurrently with our work, Skill-DisCo distills parameterized control-flow sub-graphs from successful traces offline and compiles them into callable, verified Python skills~\citep{guo2026skill}, and SIGIL compiles prose skills into typed harnesses to enforce the prescribed steps~\citep{dantanarayana2026sigil}. These methods differ in representation (text, code, graphs) but share a premise: skills are finer than tasks, so something (a planner, a graph walk, or the agent's own tool calls) must assemble them for every new task. We test that premise directly. Our skills are task-level, induced once per task type from the agent's own rollouts, and the only test-time decision is which one to use; we then measure what composition, structure and repair add on top of that choice.

\paragraph{Empirical studies of agent skills.}
Controlled evaluations increasingly find that skill gains are smaller, more conditional and harder to attribute than method papers report. SkillsBench finds that curated skills help but self-generated skills provide no benefit on average, and that focused bundles of at most three modules beat exhaustive ones~\citep{li2026skillsbench}; in software engineering, 39 of 49 public skills yield no improvement~\citep{han2026swe}, and seemingly relevant skills can make agents omit required steps or over-verify~\citep{dong2026agent}. Retrieval is a recurring bottleneck: the precision of the skills an agent actually uses falls from 29.6\% to 3.3\% as the pool grows from 5 to 100 skills~\citep{jiang2026demystifying}, selection accuracy collapses beyond a critical library size~\citep{li2026single}, and aggregate gains can hide negative effects on exactly the tasks where a skill was retrieved~\citep{cho2026skill}. Recent studies distinguish procedural and reasoning capabilities from factual knowledge, highlighting the importance of the former in improving model performance~\citep{jiang2026demystifying,wang2026rare}. Two studies used a length-matched placebo, the control we adopt: in data science, full skills are indistinguishable from their ablations and from task-irrelevant skill-formatted text~\citep{huang2026llm}, and in web development an equally long irrelevant skill reproduces most of the loss that skills cause for some models~\citep{yang2026signal}. It has also been hypothesized that strict, schema-validated environment feedback makes skills redundant~\citep{chacko2026skills}, and presentation granularity has been found not to matter once skills are available~\citep{xu2026skill}. Our analysis is consistent with the retrieval and anchoring findings, and it explains two apparent conflicts with our results. First, self-induced skills help in our setting although self-generated ones do not in SkillsBench, because ours are induced from the agent's rollouts; a procedure the model writes from its own knowledge, without rollouts, costs 8.9 and 5.1 points in our experiments. Second, the placebo effect depends on the benchmark, ranging from positive to clearly harmful, and across 84 task types the prefab's gain grows with observation length rather than shrinking.

\paragraph{Experience reuse and procedural memory.}
In the terms of CoALA, our skills are procedural memory~\citep{sumers2023cognitive}, and selecting them resembles the retrieve step of case-based reasoning~\citep{aamodt1994case}. Prior work reuses experience in several forms: verbal reflections for retrying the same task~\citep{shinn2023reflexion}; natural-language insights contrasted from successes and failures, together with retrieved trajectories~\citep{zhao2024expel,fu2024autoguide}; trajectories retrieved as exemplars~\citep{zheng2024synapse,sarukkai2026self}; manuals and rule systems~\citep{chen2024automanual}; procedural scripts~\citep{fang2026memp}; distilled reasoning strategies~\citep{ouyang2026reasoningbank}; adaptive cheatsheets~\citep{suzgun2026dynamic}; and evolving context ``playbooks'' edited by a reflector and a curator~\citep{zhang2026agentic}. Agentic Plan Caching matches new requests to cached plan templates and adapts them with a small model~\citep{zhang2026agentic}, and CORRECT reuses distilled error schemata to localize failures in multi-agent systems~\citep{yu2025correct}. Complementary studies investigate failure diagnosis at different levels, from step-wise attribution in multimodal agent trajectories~\citep{zhong2026vista} to hallucination detection through semantic-level internal reasoning graphs~\citep{hu2026detecting}. Whether abstraction beats raw experience remains contested. Accumulating an agent's own successful trajectories alone raises ALFWorld success from 73\% to 89\%~\citep{sarukkai2026self}, and plain trajectory retrieval outperforms several abstraction-based memories in a meta-learned comparison~\citep{xiong2026learning}. Distilled strategies and heuristics, however, have been reported to beat raw trajectories~\citep{ouyang2026reasoningbank,allard2026experiential} and to transfer better across vocabularies~\citep{kohar2025benchmark}. At a matched context budget we find abstraction and retrieval indistinguishable on ScienceWorld and retrieval ahead on ALFWorld. What both need is the right match: routing a task to another type's prefab costs more than removing its induced procedure. Relative to this literature, our contribution is not a new memory format but an account of which of these mechanisms carry the gain.

\paragraph{Searching and optimizing prompts and workflows.}
A large body of work searches over prompts, demonstrations or agent designs with textual feedback: OPRO, DSPy and MIPRO, TextGrad and GEPA optimize instructions and demonstrations~\citep{yang2024large,khattab2023dspy,opsahl2024optimizing,yuksekgonul2025optimizing,agrawal2026gepa}; AFlow runs Monte Carlo tree search over code-represented workflows~\citep{zhang2025aflow}; and ADAS searches over agent designs with a meta-agent~\citep{hu2025automated}. Recent diagnostics find that many optimization runs fall below the zero-shot prompt~\citep{zhang2026prompt} and that a single revision loop can match complex prompt search~\citep{chang2026naive}. We reach the same conclusion for skills with the search budget held fixed: shortest skeleton, one-shot induction, iterative refinement, best-of-$N$ and MCTS land within the run-to-run noise, the value proxy that the search maximizes does not predict the size of real improvements, and textual-gradient patches of a prefab leave both benchmarks unchanged. The disconnect between proxy values and actual performance gains echoes broader concerns about the reliability of reward signals in optimization~\citep{zhong2025comprehensive}.

\paragraph{Less is more in agent design.}
Our study belongs to a growing set of equal-budget re-examinations of agent complexity. A three-phase pipeline without an agent loop was competitive with software-engineering agents~\citep{xia2024agentless}; automatically designed multi-agent systems underperform self-consistent chain-of-thought at up to ten times the cost~\citep{jwalapuram2026illusion}; single agents match multi-agent systems once thinking tokens are equalized~\citep{tran2026single}; and LLM-synthesized tools help web agents only when the tool user is weaker than the tool author~\citep{lou2026tool}. We ask the analogous question for skill orchestration, and report every comparison against its benchmark's run-to-run noise.

\section{Implementation Details}
\label{app:impl}

\paragraph{Models.}
We use three agent models: DeepSeek-V3.2, Qwen3-235B-A22B-Instruct-2507, and Qwen3-8B. All models are served locally through OpenAI-compatible endpoints.

\paragraph{Decoding.}
All methods within the same comparison use the same decoding configuration: temperature $0$, top-$p$ $1$, and seed $0$. The maximum generation budget is $32{,}768$ tokens. Mining and slot binding use the same default decoding policy. For procedure induction, the candidate set contains one greedy generation and additional sampled generations produced with temperature $0.7$.

\paragraph{Episode limits.}
ALFWorld, ScienceWorld, and WebShop use a maximum of $30$ environment interactions per episode, while MedCalc-Bench uses $15$. For terminal-based tasks, we allow up to $60$ interaction steps, with a $120$-second timeout for each command. When an episode reaches its interaction limit, we use the reward reported by the environment at that point without retrying the episode. Crashed episodes are counted as failures.

\paragraph{Prefab compilation.}
Table~\ref{tab:hyperparams} lists the constants used during offline prefab compilation and online slot binding. The core prompts are reproduced in Figures~\ref{fig:prompt-proc}, \ref{fig:prompt-rule}, \ref{fig:prompt-judge}, and \ref{fig:prompt-slot}.

\begin{table}[t]
\centering
\caption{Constants used for prefab compilation and inference.}
\label{tab:hyperparams}
\small
\begin{tabular}{lc}
\toprule
Constant & Value \\
\midrule
Success threshold $\gamma$ & 0.75 \\
Minimum successes before verified resampling & 3 \\
Navigation window for backbone extraction & 4 steps \\
Backbones shown for procedure induction & at most 8 \\
Procedure candidates & 3 \\
Sampling temperature for non-greedy candidates & 0.7 \\
Maximum procedure length & 14 steps \\
Rules proposed per task type & at most 6 \\
Minimum rule support on each side & 3 \\
Minimum outcome gap for rule acceptance & 0.20 \\
Termination statistic trigger & at least 25\% of failures \\
Exemplar attachment criterion & $\leq 5$ successes or coverage $<0.6$ \\
Maximum slot value length & 4 words \\
\bottomrule
\end{tabular}
\end{table}

\paragraph{Compute.}
All experiments are conducted on a server equipped with eight NVIDIA H200 GPUs.

\section{Additional Results}
\label{app:experiments}

\subsection{Iterating on Prefab-Augmented Trajectories}
\label{app:iteration}

We replay the compiled prefabs on the training instances and compile a second round of prefabs from these prefab-augmented trajectories. On ScienceWorld with DeepSeek-V3.2, the second round raises the score from 86.3 to 89.0 on the seen split and from 79.4 to 84.4 on the unseen split, which also exceeds the 81.3 achieved by GraSP.

\begin{figure}[!h]
    \centering
    \includegraphics[width=\linewidth]{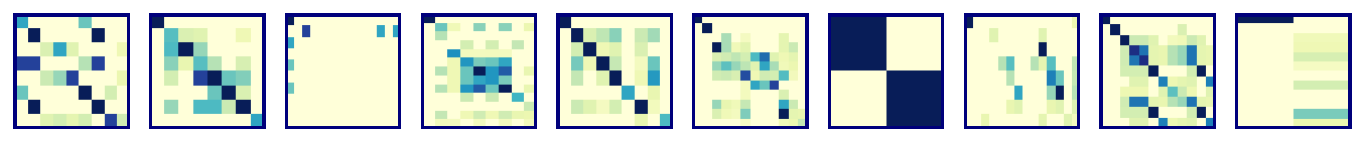}
    \caption{\textbf{Procedures of the first and second round} for the ten ScienceWorld task types with the largest gains. Rows are first-round steps, columns are second-round steps, and a darker cell means a larger word overlap.}
    \label{fig:iteration}
\end{figure}

Figure~\ref{fig:iteration} aligns the first- and second-round procedures for the ten task types with the largest gains. In six types, the alignment retains a clear diagonal: the second round preserves the overall order while revising, inserting, or merging individual steps. In three types, few steps align, indicating that the second round replaces the original procedure with a different composition. Thus, recompilation can improve a prefab in two ways: refining a useful execution skeleton or re-inducing a procedure whose original composition was wrong. Both updates are made from training trajectories before test time.

\subsection{Evaluation on Long-Horizon Terminal Tasks}
\label{app:lhtb-software-engineering}

\paragraph{Tasks and evaluation.}
To examine whether SkillRSI extends to more complex terminal workflows, we evaluate it on seven software-engineering tasks selected from Long-Horizon Terminal Benchmark (LHTB)~\citep{li2026long}. The tasks cover paper reproduction, library implementation, data auditing, dependency migration, and hardware debugging; Table~\ref{tab:lhtb-se-tasks} summarizes each task. Every task runs in an isolated Linux container and is graded by its task-specific verifier. We report reward as the percentage of verifier checks passed, macro-averaged with equal weight across the seven tasks. All methods use \texttt{deepseek-v32} and are allowed at most 60 environment interactions per task.

\begin{table*}[t]
  \centering
  \small
  \caption{The software-engineering subset of LHTB. Each task is executed in its own container and evaluated by its task-specific verifier.}
  \label{tab:lhtb-se-tasks}
  \begin{tabularx}{\textwidth}{@{}p{0.28\textwidth}X@{}}
    \toprule
    Task & Description \\
    \midrule
    alp-paper-reproduction
    & Reproduce ALP-style lossless floating-point compression, including
    sample-based parameter selection, frame-of-reference encoding, exception
    handling, an ALP-RD fallback, and exact floating-point round-trip checks. \\

    commit0-multilib-tdd
    & Reimplement TinyDB, sortedcontainers, and cachetools from projects whose
    function bodies have been replaced with stubs. The agent writes its own
    tests from the documentation and is evaluated with hidden tests. \\

    foldseek-paper-reproduction
    & Reproduce a Foldseek-style protein-structure search pipeline, including
    PDB parsing, a 3Di-like structural alphabet, k-mer prefiltering, local
    alignment, and structure-based ranking. \\

    great-expectations-audit
    & Build a multi-table data-quality pipeline with Great Expectations to
    clean and validate customer, order, payment, and refund records, quarantine
    anomalies, and reconcile financial totals. \\

    langchain-version-migration
    & Migrate a legacy LangChain application to
    \texttt{langchain==1.3.4} while preserving its CLI, public Python API,
    historical-session replay, multi-turn memory, and dynamic routing. \\

    riscv-core-debug
    & Diagnose and repair injected defects in an out-of-order RV32GCB
    SystemVerilog processor using targeted ISA tests, architectural tests,
    co-simulation, and formal verification. \\

    unison-paper-reproduction
    & Reproduce a UNISON-style parallel network simulator with fine-grained
    logical-process partitioning, load-adaptive scheduling, and deterministic
    event execution, and validate it on fat-tree workloads. \\
    \bottomrule
  \end{tabularx}
\end{table*}

\paragraph{Skill library construction.}
The reference skill library for this terminal evaluation is derived from the
software-engineering skill taxonomy in TMax-15K~\citep{ivison2026tmax}.
For each of its seven skill types, we provide the type name and its list of
primitive skills to a language model and synthesize one Markdown skill
document. The resulting library therefore contains seven documents, each
organizing the primitives of one type into procedural guidance for the agent.
This construction reads only the TMax-15K taxonomy; it does not use LHTB task
descriptions, LHTB trajectories, or LHTB evaluation results.

\paragraph{Results.}
Table~\ref{tab:lhtb-se-results} reports macro-averaged reward and mean
environment interactions. SkillRSI obtains the highest reward, 35.44, which
is 2.60 percentage points above GraSP and 9.74 points above ReAct. Its mean
interaction count is 52.7, compared with 58.3 for GraSP. These results
suggest that a task-type prefab can remain useful in longer terminal workflows,
although the absolute reward also shows that these tasks remain difficult.
Interaction counts alone should not be interpreted as execution efficiency:
failed or prematurely terminated trajectories may also contain fewer steps.

\begin{table}[t]
  \centering
  \caption{\textbf{Results on seven selected LHTB tasks.}
  Each entry reports macro-average reward (\%) / mean environment steps.
  All methods use \texttt{deepseek-v32} with a 60-step limit.}
  \label{tab:lhtb-se-results}
  \small
  \setlength{\tabcolsep}{5pt}
  \resizebox{\linewidth}{!}{%
    \begin{tabular}{lccccccc}
      \toprule
      Method & ReAct & Reflexion & ExpeL & ReAct + Skills
             & SkillNet & GraSP & SkillRSI \\
      \midrule
      Reward / steps
             & 25.7/47.9 & 24.53/57.1 & 20.87/49.7
             & 30.40/48.3 & 31.99/55.7 & 32.84/58.3
             & \textbf{35.44}/52.7 \\
      \bottomrule
    \end{tabular}%
  }
\end{table}

\color{black}
\paragraph{\revblue{Further Evaluation on Long-Horizon Benchmarks}}
\color{black}

\revblue{
We further evaluate SkillRSI with
DeepSeek-V4.1-Flash-1017~\citep{xu2026deepseek}
on DocOps~\citep{jiang2026docops},
the software-engineering subset of
Terminal-Bench 2.0~\citep{merrill2026terminal},
FeatureBench Lite~\citep{zhou2026featurebench},
and DeepSWE~\citep{huang2026deepswe}.
DocOps uses its official document skills.
For the three software-engineering benchmarks, we reuse the same
skill library described in
Appendix~\ref{app:lhtb-software-engineering}.
This evaluation extends the study to document operations and
software-engineering workflows with a newer backbone.
}

\begin{table*}[t]
\centering
\color{black}
\small
\setlength{\tabcolsep}{4pt}
\resizebox{\linewidth}{!}{%
\begin{tabular}{lcccccccc}
\toprule
\multirow{2}{*}{Method}
& \multicolumn{2}{c}{DocOps}
& \multicolumn{2}{c}{Terminal-Bench 2.0}
& \multicolumn{2}{c}{FeatureBench Lite}
& \multicolumn{2}{c}{DeepSWE} \\
\cmidrule(lr){2-3}
\cmidrule(lr){4-5}
\cmidrule(lr){6-7}
\cmidrule(lr){8-9}
& R$\uparrow$ & S$\downarrow$
& R$\uparrow$ & S$\downarrow$
& R$\uparrow$ & S$\downarrow$
& R$\uparrow$ & S$\downarrow$ \\
\midrule
ReAct
& 13.6 & 143.5
& 68.2 & 28.7
& 85.3 & 123.9
& 71.0 & 92.1 \\
ReAct + Skills
& 25.0 & 136.7
& 52.0 & 48.2
& 85.4 & 117.3
& 73.3 & 87.1 \\
SkillNet
& 18.3 & 50.6
& 50.0 & 31.8
& 83.6 & 107.2
& 73.3 & 76.6 \\
GraSP
& 19.6 & 35.7
& 70.8 & 37.8
& 83.8 & 118.0
& 69.0 & 87.7 \\
SkillRSI
& 26.7 & 37.7
& 88.5 & 39.8
& 87.4 & 113.2
& 76.7 & 89.1 \\
\bottomrule
\end{tabular}%
}
\caption{\revblue{
Further evaluation on more long horizon benchmarks with DeepSeek-V4.1-Flash-1017. R denotes the benchmark reward scaled to 100, and S denotes the mean interaction steps count.
}}
\label{tab:long_horizon_flash}
\end{table*}

\revblue{
Table~\ref{tab:long_horizon_flash} shows that SkillRSI achieves
the highest reward on all four benchmarks, exceeding the strongest
baseline in each setting by 1.7, 17.7, 2.0, and 3.4 points,
respectively. On the software-engineering subset of Terminal-Bench 2.0,
SkillRSI reaches 88.5, compared with 70.8 for GraSP.
On DocOps, it improves reward from 25.0 to 26.7 over ReAct+Skills
while reducing the mean interaction count from 136.7 to 37.7,
a 72.4\% reduction. These results further demonstrate that our methods remains effective across more long horizon benchmarks with a newer backbone.
}

\subsection{Predefined Task Types versus Clustering}
\label{app:clusters}

The main experiments use task types predefined by each benchmark. We examine whether these types are necessary by instead clustering the training task descriptions and treating each cluster as a task type. We then compile one prefab per cluster using the same procedure as for the predefined types. For a controlled comparison, neither arm in Table~\ref{tab:clusters} uses verified refinement; consequently, the ScienceWorld result for predefined types differs from that of the full method in the main experiments. Clustering preserves nearly all of the performance obtained with predefined types: the score changes from 97.8 to 95.0 on ALFWorld and from 84.6 to 85.3 on ScienceWorld. Both cluster-based results also exceed the corresponding single-global-prefab baselines. These results suggest that SkillRSI can form useful groups directly from training task descriptions when task types are not provided.

\begin{table}[!ht]
\centering
\caption{\textbf{Predefined task types versus clusters of training task descriptions.} Parentheses indicate the number of clusters. Neither prefab variant uses verified refinement.}
\label{tab:clusters}
\small
\begin{tabular}{lcccc}
\toprule
& Predefined types & Clusters & One global prefab & ReAct \\
\midrule
ALFWorld    & 97.8 & 95.0 (12) & 92.2 & 63.9 \\
ScienceWorld & 84.6 & 85.3 (24) & 72.4 & 71.5 \\
\bottomrule
\end{tabular}
\end{table}

\color{black}
\subsection{\revblue{Robustness to Prefab Misrouting}}
\label{app:misrouting}
\color{black}

\revblue{
We evaluate the robustness of prefab selection on ScienceWorld
with DeepSeek-V4.1-Flash-1017~\citep{xu2026deepseek}.
The original router selects the correct task type on all evaluated
instances. To measure sensitivity to routing errors, we replace its
selected prefab with one from a randomly chosen incorrect type
on 25\%, 50\%, or 100\% of the evaluation tasks.
We additionally consider nearest wrong-type routing, which selects
the highest-scoring incorrect type under the same router.
All conditions use the same prefab library and evaluation tasks.
}

\begin{table}[t]
\centering
\color{black}
\small
\setlength{\tabcolsep}{4pt}
\begin{tabular}{lcccc}
\toprule
\multirow{2}{*}{Routing setting}
& \multicolumn{2}{c}{Seen}
& \multicolumn{2}{c}{Unseen} \\
\cmidrule(lr){2-3}
\cmidrule(lr){4-5}
& R$\uparrow$ & S$\downarrow$
& R$\uparrow$ & S$\downarrow$ \\
\midrule
Original routing
& 88.91 & 13.59 & 85.89 & 15.41 \\
25\% random misrouting
& 87.62 & 14.59 & 85.14 & 15.52 \\
50\% random misrouting
& 86.27 & 14.78 & 83.83 & 15.33 \\
100\% random misrouting
& 83.27 & 15.52 & 78.82 & 16.14 \\
Nearest wrong-type routing
& 86.05 & 12.64 & 79.18 & 15.09 \\
\bottomrule
\end{tabular}
\caption{\revblue{
Controlled prefab misrouting on ScienceWorld with
DeepSeek-V4.1-Flash-1017.
R denotes reward scaled to 100,
and S denotes the mean interaction count.
Nearest wrong-type routing assigns every task to the
highest-scoring incorrect type.
}}
\label{tab:misrouting_flash}
\end{table}

\revblue{
Table~\ref{tab:misrouting_flash} shows that prefab-guided execution
retains high reward under routing perturbations.
With 25\% random misrouting, seen and unseen rewards remain
87.62 and 85.14, within 1.29 and 0.75 points of the original routing
condition. At 50\% misrouting, rewards remain 86.27 and 83.83.
Even when every task receives a randomly selected wrong-type
prefab, the agent retains rewards of 83.27 and 78.82.
Nearest wrong-type routing yields 86.05 and 79.18,
including a 2.78-point seen-reward improvement over fully random
misrouting.
Together, these results show that execution retains substantial
performance as routing errors increase, while correct task-type
selection delivers the highest reward on both splits.
}

\subsection{Prefabs against Retrieved Raw Trajectories}
\label{app:retrieval}

A simple alternative to compiling a prefab is to retrieve successful
trajectories and place them directly in the agent's prompt. We retrieve
the top eight trajectories for each evaluation task, matching the number
of trajectories during prefab compilation.
Retrieval is performed either within the routed task type or across the
full training pool. For comparison, ``compiled procedure only'' provides
the induced sequence of steps without the other prefab components.

On ALFWorld, both retrieval variants outperform the compiled procedure
alone: reward rises from 86.7 to 90.0 with within-type retrieval and to
92.2 with global retrieval. On ScienceWorld, within-type retrieval scores
86.8, compared with 85.7 for the procedure, while global retrieval also
scores 85.7. The full prefab achieves the highest reward on both
benchmarks, reaching 97.8 on ALFWorld and 87.8 on ScienceWorld.
These results show that raw successful trajectories are a strong source
of guidance. They also show that the complete prefab performs better
than either the procedure alone or the top-eight retrieval baselines.

\begin{table}[!ht]
\centering
\caption{Retrieved raw trajectories against the compiled procedure. Tokens are the length of the injected text on ALFWorld.}
\label{tab:retrieval}
\small
\begin{tabular}{lcccc}
\toprule
\multirow{2}{*}{Injected into the prompt}
& \multicolumn{2}{c}{ALFWorld}
& \multicolumn{2}{c}{ScienceWorld} \\
\cmidrule(lr){2-3}\cmidrule(lr){4-5}
& R$\uparrow$ & S$\downarrow$ & R$\uparrow$ & S$\downarrow$ \\
\midrule
Nothing (ReAct) & 63.9 & 19.5 & 71.5 & 18.1 \\
Compiled procedure only & 86.7 & 14.0 & 85.7 & 14.7 \\
8 trajectories of the routed type & 90.0 & 13.0 & 86.8 & 15.2 \\
8 trajectories retrieved globally & 92.2 & 12.3 & 85.7 & 14.4 \\
Full prefab & \textbf{97.8} & \textbf{9.2} & \textbf{87.8} & \textbf{13.1} \\
\bottomrule
\end{tabular}
\end{table}

\color{black}
\subsection{\revblue{Cross-Model Trajectory Reuse and Compilation}}
\label{app:small_model_reuse}
\color{black}

\revblue{
We examine whether small model can benefit from trajectories generated
by strong models, either by using the original execution records as
guidance or by using prefabs compiled from those trajectories. Qwen3-8B performs all evaluation tasks in this experiment.
}

\revblue{
For direct use of trajectories, we retrieve up to eight successful DeepSeek execution records according to the similarity between the task descriptions. The records are retrieved from the candidate trajectories used for procedure compilation within the corresponding task type. Each record contains the original task description, reasoning, actions, and observations, with skill documents removed from the original system message. For comparison under the same context budget, we retrieve the single most similar record and give it the context budget of the corresponding prefab compiled by DeepSeek.
}

\revblue{
We also ask Qwen3-8B to compile prefabs from DeepSeek trajectories and then use these prefabs to perform the evaluation tasks. For comparison, we include prefabs compiled by Qwen3-8B from its own trajectories and prefabs compiled by DeepSeek from DeepSeek trajectories. These conditions compare both the source of the trajectories and the model used to compile the prefabs.
}

\begin{table*}[t]
\centering
\color{black}
\small
\setlength{\tabcolsep}{3.5pt}
\resizebox{\linewidth}{!}{%
\begin{tabular}{lcccccccccccc}
\toprule
\multirow{3}{*}{Input to Qwen3-8B}
& \multicolumn{4}{c}{ALFWorld}
& \multicolumn{2}{c}{WebShop}
& \multicolumn{4}{c}{ScienceWorld}
& \multicolumn{2}{c}{MedCalc} \\
\cmidrule(lr){2-5}
\cmidrule(lr){6-7}
\cmidrule(lr){8-11}
\cmidrule(lr){12-13}
& \multicolumn{2}{c}{Seen}
& \multicolumn{2}{c}{Unseen}
& \multicolumn{2}{c}{Seen}
& \multicolumn{2}{c}{Seen}
& \multicolumn{2}{c}{Unseen}
& \multicolumn{2}{c}{Seen} \\
\cmidrule(lr){2-3}
\cmidrule(lr){4-5}
\cmidrule(lr){6-7}
\cmidrule(lr){8-9}
\cmidrule(lr){10-11}
\cmidrule(lr){12-13}
& R$\uparrow$ & S$\downarrow$
& R$\uparrow$ & S$\downarrow$
& R$\uparrow$ & S$\downarrow$
& R$\uparrow$ & S$\downarrow$
& R$\uparrow$ & S$\downarrow$
& R$\uparrow$ & S$\downarrow$ \\
\midrule
DeepSeek trajectories (full)
& 79.7 & 13.9
& 82.8 & 13.5
& 25.9 & 20.9
& 75.9 & 15.0
& 67.8 & 17.1
& 83.5 & 2.6 \\
\shortstack[l]{DeepSeek trajectory\\(same context budget)}
& 28.6 & 25.3
& 35.8 & 24.7
& 5.3 & 27.6
& 60.6 & 18.5
& 49.5 & 20.4
& 42.8 & 3.5 \\
\shortstack[l]{Prefab: DeepSeek-V3.2 $\rightarrow$ Qwen3-8B}
& 74.3 & 14.1
& 76.9 & 15.0
& 24.0 & 21.0
& 72.9 & 15.2
& 68.6 & 16.3
& 65.2 & 6.5 \\
\shortstack[l]{Prefab: Qwen3-8B $\rightarrow$ Qwen3-8B}
& 81.4 & 12.9
& 79.9 & 13.7
& 38.9 & 11.6
& 76.8 & 15.1
& 71.3 & 16.6
& 85.6 & 2.0 \\
\shortstack[l]{Prefab: DeepSeek-V3.2 $\rightarrow$ DeepSeek-V3.2}
& 86.4 & 12.0
& 91.8 & 11.7
& 41.7 & 15.3
& 77.0 & 14.4
& 73.0 & 16.0
& 84.2 & 2.0 \\
\bottomrule
\end{tabular}%
}
\caption{\revblue{
Using Qwen3-8B to performs all evaluation tasks. The first row provides up to eight original successful records. The second row provides one record with the same context budget as the corresponding prefab compiled by DeepSeek. In the prefab rows, the model to the left of $\rightarrow$ generates the trajectories, and the model to the right compiles them into prefabs. R denotes the benchmark reward scaled to 100, and S denotes the mean interaction steps count.
}}
\label{tab:small_model_reuse}
\end{table*}

\revblue{
Table~\ref{tab:small_model_reuse} shows that prefabs compiled by DeepSeek achieve higher reward than the full DeepSeek trajectories in all six settings, with gains of 0.7--15.8 points. When the retrieved trajectory is given the same context budget as the corresponding prefab, the reward gains are 16.4--57.8 points. These results show that compiling DeepSeek trajectories into procedures provides effective guidance for Qwen3-8B under
a limited context budget.
}

\revblue{
For the same DeepSeek trajectory source, prefabs compiled by DeepSeek also achieve higher reward than those compiled by Qwen3-8B in all six settings, by 4.1--19.0 points. Compared with prefabs compiled by Qwen3-8B from its own trajectories, prefabs compiled by DeepSeek improve reward in five of six settings, by 3.4 points on average and 11.9 points on ALFWorld unseen. These results show that cross-model gains come from transferring compiled prefabs rather than trajectories alone. Providing DeepSeek trajectories to Qwen3-8B, either as execution guidance or for prefab compilation, yields lower average reward than using prefabs compiled by Qwen3-8B from its own trajectories, whereas reusing prefabs compiled by DeepSeek improves average reward.
}

\subsection{Searching over Prefabs}
\label{app:search}

If test time orchestration is replaced by compilation, one question is whether a more expensive search during compilation yields better prefabs. We compare five ways of producing the procedure for each task type. Table~\ref{tab:search} shows no consistent gain in reward or reduction in interaction steps from additional search. On ALFWorld, MCTS reaches the highest reward of 97.8, but the one shot procedure uses fewer steps. On ScienceWorld, one shot compilation achieves the highest reward of 86.1, while the shortest successful backbone uses the fewest steps. The differences in reward are small relative to the variation between runs. In our experiments, MCTS usually expands along a single chain because many candidates receive the maximum verification reward, leaving little signal for choosing among branches.

\begin{table*}[!ht]
  \centering
  \caption{Reward and mean interaction steps for different ways of producing procedures.}
  \label{tab:search}
  \small
  \begin{tabular}{lcccc}
  \toprule
  & \multicolumn{2}{c}{ALFWorld}
  & \multicolumn{2}{c}{ScienceWorld} \\
  \cmidrule(lr){2-3}
  \cmidrule(lr){4-5}
  Procedure produced by
  & R $\uparrow$ & S $\downarrow$
  & R $\uparrow$ & S $\downarrow$ \\
  \midrule
  Shortest successful backbone & 96.7 & 9.4 & 85.5 & 12.9 \\
  One shot compilation & 97.2 & 9.0 & 86.1 & 13.3 \\
  Iterative refinement & 96.7 & 9.0 & 85.9 & 13.6 \\
  Best of $N$ with verified value & 97.2 & 9.1 & 84.8 & 13.6 \\
  MCTS & 97.8 & 9.4 & 85.6 & 13.4 \\
  \bottomrule
  \end{tabular}
\end{table*}

\subsection{Sensitivity to Compilation Hyperparameters}
\label{app:hyper}

We change one compilation hyperparameter at a time on the ScienceWorld selection pool, namely the success threshold $\gamma$, the number of backbones shown to the LLM and the order in which backbones are chosen.

\begin{table}[!ht]
\centering
\caption{Sensitivity to compilation hyperparameters on the ScienceWorld selection pool.}
\label{tab:hyper}
\small
\begin{tabular}{lc}
\toprule
Setting & ScienceWorld \\
\midrule
Default ($\gamma=0.75$, 8 backbones, fewest actions first) & 87.8 \\
Success threshold $\gamma=0.5$ & 88.3 \\
16 backbones shown to the LLM & 88.3 \\
Highest-reward backbones first & 87.7 \\
\bottomrule
\end{tabular}
\end{table}

\subsection{Robustness of Prefab Selection}
\label{app:routing}

SkillRSI selects a prefab with a router fitted on training task descriptions. We test two stresses. First, every evaluation task description is rewritten by an LLM that keeps the entities verbatim, and only the router reads the rewritten text. Second, the task types of two benchmarks are merged into one table, and we measure how often a task is routed into a different benchmark.

\begin{table}[!ht]
\centering
\caption{Prefab selection under rewritten task descriptions and a merged table of all benchmarks.}
\label{tab:routing}
\small
\resizebox{\linewidth}{!}{%
\begin{tabular}{lcccc}
\toprule
& Same type after rewriting & Score before & Score after & Routed to another benchmark \\
\midrule
ALFWorld & 163/180 (90.6\%) & 97.8 & 96.1 & 0.0\% \\
ScienceWorld & 93/94 (98.9\%) & 87.8 & 87.1 & 0.0\% \\
\bottomrule
\end{tabular}%
}
\end{table}

\subsection{Replacing Components with Alternatives}
\label{app:replace}

Table~\ref{tab:leaveoneout} removes components. Here each component is replaced by an alternative instead, which separates the cost of missing a component from the cost of a wrong one. The procedure is replaced by one written by the model from its own knowledge without any trajectory, or by the procedure before verified refinement, the router is replaced by the oracle task type, and the exemplar is replaced by a random successful trajectory of the same type.

\begin{table}[!ht]
\centering
\caption{Replacing one component of the full prefab on the selection pools.}
\label{tab:replace}
\small
\begin{tabular}{lcc}
\toprule
Substitution & ALFWorld & ScienceWorld \\
\midrule
Full prefab & 97.8 & 87.8 \\
Router $\rightarrow$ oracle task type & 96.7 & 86.4 \\
Procedure $\rightarrow$ written from model knowledge & 88.9 & 82.7 \\
Procedure $\rightarrow$ before verified refinement & 97.8 & 84.6 \\
Exemplar $\rightarrow$ random same-type trajectory & 96.1 & 86.7 \\
\bottomrule
\end{tabular}
\end{table}

\subsection{Run-to-Run Variance}
\label{app:variance}

To assess variation between runs, we evaluate the same configuration twice with temperature zero. Table~\ref{tab:noise} reports the absolute difference in reward between the two runs. Across the tested configurations, the difference is 1.1--1.6 points on ALFWorld, 0.0--1.1 points on ScienceWorld, 0.2 points on WebShop, and 0.4--0.6 points on MedCalc-Bench. We use these observed differences as a reference when interpreting small changes in the analysis experiments.

\begin{table}[!ht]
\centering
\caption{Absolute difference in reward between two runs of the same configuration with temperature zero. Ranges summarize the tested configurations.}
\label{tab:noise}
\small
\begin{tabular}{lcc}
\toprule
Benchmark & Reward type & Difference in reward \\
\midrule
ALFWorld & Binary success & 1.1--1.6 \\
ScienceWorld & Partial credit & 0.0--1.1 \\
WebShop & Partial credit & 0.2 \\
MedCalc-Bench & Binary correctness & 0.4--0.6 \\
\bottomrule
\end{tabular}
\end{table}

\subsection{Offline Compilation Cost and Amortization}
\label{app:amortization}

SkillRSI incurs a one-time cost to compile training trajectories into a reusable prefab table, while ReAct+Skills loads skills during each execution. We measure this tradeoff on ScienceWorld using the complete table of 24 task types and all 211 evaluation episodes. Input and output tokens are counted with the same method.

At test time, SkillRSI uses an average of 32.6k input tokens and 0.7k output tokens per episode, for a total of 33.3k tokens. ReAct+Skills uses 98.1k input tokens and 1.1k output tokens, for a total of 99.2k tokens. SkillRSI therefore uses 65.9k fewer tokens per episode in this comparison. Compiling the complete ScienceWorld prefab table requires 205 offline LLM calls, comprising 220.5k input tokens and 20.6k output tokens, or 241.1k tokens in total.

Let $C_{\mathrm{off}}$ denote the one-time cost of compiling the complete table, and let $C_{\mathrm{FS}}$ and $C_{\mathrm{base}}$ denote the mean online token costs per episode of SkillRSI and ReAct+Skills. After $N$ episodes, the amortized token cost per episode of SkillRSI is
\begin{equation}
    C_{\mathrm{amort}}(N)
    =
    C_{\mathrm{FS}}+\frac{C_{\mathrm{off}}}{N}.
\end{equation}
The compilation cost is recovered when the cumulative online savings exceed $C_{\mathrm{off}}$. For ScienceWorld, the break-even point is
\begin{equation}
    N^{*}
    =
    \frac{C_{\mathrm{off}}}{C_{\mathrm{base}}-C_{\mathrm{FS}}}
    =
    \frac{241.1}{99.2-33.3}
    =
    3.66.
\end{equation}
Thus, even when the cost of compiling all 24 task types is charged before any evaluation episode, SkillRSI recovers that cost during the fourth episode. Across all 211 episodes, its total estimated token use, including compilation, is 7.27 million tokens, compared with 20.93 million tokens for ReAct+Skills.

\section{Algorithm}
\label{app:algorithm}

The pipeline reads mining rollouts consisting of task text, task labels, rewards, actions, and
observations, and compiles a flat table that maps each task family to a prefab.
No benchmark-specific procedure is written by hand beyond the adapter interface, which provides
rollout loading, the environment action grammar, reward normalization, action validity tests, and
environment-specific interface statistics.
All numerical hyperparameters used below are specified separately in the implementation details.

\begin{algorithm}[t]
\caption{Mining the flat prefab table (offline)}
\label{alg:mining}
\begin{algorithmic}[1]
\Require mining rollouts $R$, success threshold $\gamma$, procedure candidate set size
$N_{\mathrm{cand}}$, backbone sampling budget $B$
\State \textbf{Verified resampling:}
for each task family with insufficient successful rollouts, re-run the base agent on failed mining
instances and retain only newly verified successes according to the training reward
\State \textbf{Router:}
fit a TF-IDF centroid classifier from agent-visible task descriptions to task-family labels

\ForAll{task-family labels $\ell$}
    \State \textbf{Execution backbones:}
    reduce each rollout of $\ell$ to its valid state-changing actions; retain navigation only when it
    leads to a retained state-changing action, and collapse other stretches into an exploration marker

    \State \textbf{Procedure induction:}
    select up to $B$ successful rollouts with short execution backbones, generate
    $N_{\mathrm{cand}}$ slotted procedure candidates with the LLM, and retain the candidate with the
    highest mean LCS-F1 against the observed backbones

    \State \textbf{Outcome-verified rules:}
    propose checkable rules from balanced successful and failed rollouts and their outcome statistics;
    use an independent LLM judge to label additional rollouts as following, violating, or not
    applicable, and retain only rules satisfying the required support and outcome-margin criteria

    \State \textbf{Interface statistics:}
    estimate environment-exposed priors and interaction statistics from successful rollouts when
    such information is available through the adapter

    \State \textbf{Optional exemplar:}
    when the induced procedure has insufficient successful support or insufficient backbone coverage,
    attach a representative successful training rollout of the task family

    \State assemble the initial prefab
    $T[\ell] \gets
    (\mathrm{procedure},\mathrm{rules},\mathrm{priors},\mathrm{example})$
\EndFor

\State \textbf{Label-verified refinement:}
for task families whose prefabs still fail on training tasks, propose revised procedures from failed
rollouts and their training labels; replay each revision on held-out training instances and replace
the current procedure only when its verified reward improves

\State \Return flat table
$T:\ell\mapsto
(\mathrm{procedure},\mathrm{rules},\mathrm{priors},\mathrm{example})$
\end{algorithmic}
\end{algorithm}

\begin{algorithm}[t]
\caption{Prefab hydration and execution (online)}
\label{alg:inference}
\begin{algorithmic}[1]
\Require task description $q$, flat table $T$, base system prompt $P$

\State $\ell \gets \textsc{Route}(q)$
\Comment{TF-IDF nearest-centroid lookup; no LLM invocation}

\State $\sigma \gets
\textsc{BindSlots}
(T[\ell].\mathrm{procedure},
 T[\ell].\mathrm{slots},
 q)$
\Comment{bind slots using values copied from the task description}

\State $C \gets
\textsc{Render}
(T[\ell].\mathrm{procedure},
 \sigma,
 T[\ell].\mathrm{priors},
 T[\ell].\mathrm{rules},
 T[\ell].\mathrm{example})$

\State run the unmodified ReAct loop with initial context
$P \mathbin\Vert C$
until the environment terminates or the interaction budget is exhausted

\end{algorithmic}
\end{algorithm}

At inference time, slot binding is the only additional LLM-based compilation operation.
Routing is implemented as a nearest-centroid lookup, while the procedure, verified rules,
interface statistics, and optional exemplar are read directly from the precompiled flat table.
No skill retrieval, graph construction, per-task composition, or online repair is performed during
execution.

\section{Prompt Templates}
\label{app:prompts}

SkillRSI uses a small set of structured prompts during prefab compilation and inference.
The prompts correspond directly to the main stages described in Section~\ref{sec:method}:
(i) inducing a reusable procedure from successful execution backbones,
(ii) proposing and verifying outcome-related rules from successful and failed trajectories,
and (iii) binding procedure slots to a concrete task at inference time.
We provide the exact templates below for reproducibility.
The task trajectories, action grammar, candidate rules, and task descriptions are inserted into
the corresponding placeholders when the prompts are instantiated.

\paragraph{Procedure induction.}
The first prompt converts multiple successful execution backbones of the same task family into a
single reusable procedure. The prompt explicitly asks the model to preserve the observed action
syntax, abstract task-specific arguments into named slots, and avoid introducing actions that were
not supported by the trajectories.

\begin{figure*}[t]
\begin{tcolorbox}[
    colframe = gray,
    colback = gray!5!white,
    coltitle = white,
    coltext = black,
    fonttitle = \bfseries,
    title = {Procedure induction (mining)},
    boxrule = 0.5pt,
    arc = 2mm,
    width = \textwidth,
    left = 7pt,
    right = 7pt,
    top = 6pt,
    bottom = 6pt
]
\fontsize{10pt}{11.5pt}\selectfont

You are an agent-programming assistant that extracts reusable procedures from successful
interaction trajectories.

Your goal is to write one reusable \textbf{PROCEDURE} for a single task family in an
interactive text environment.

You are given several successful training rollouts from this family.
Each rollout has already been reduced to its causal actions.
The marker \texttt{(explore / inspect)} denotes collapsed search or inspection behavior.

\textbf{Requirements:}

\begin{itemize}
    \item Write a numbered procedure with one environment action per step.
    \item Write each action in backticks using the \textbf{exact action syntax} observed in the rollouts.
    Use only action forms that occur in the provided rollouts.
    \item Arguments that vary across rollouts must become role-based placeholders in braces,
    e.g., \texttt{\{target\}}. Arguments that remain constant across rollouts should stay verbatim.
    \item If an action repeats, compress it into one step using
    \texttt{repeat until <observable condition>}.
    \item Do not create a numbered step for \texttt{(explore / inspect)}.
    Instead, fold the search into the step that requires the object,
    e.g., ``find X, then \texttt{pick up X}''.
    \item Add a short parenthetical precondition or branch only when it is directly visible
    in the provided rollouts.
    \item Do not invent unsupported actions or steps.
    \item Use at most 14 numbered steps.
\end{itemize}

After the procedure, output a line \texttt{SLOTS:}, followed by one line for each placeholder:

\texttt{\{name\}: what it refers to in the task description}

\textbf{Output only the procedure and the SLOTS block.}

\end{tcolorbox}
\caption{Procedure induction prompt. It is applied once per task family to successful execution
backbones. Multiple procedure candidates are sampled, and SkillRSI retains the candidate whose
action-type sequence best covers the observed backbones according to LCS-F1.}
\label{fig:prompt-proc}
\end{figure*}

\paragraph{Rule proposal.}
The induced procedure captures the execution path shared by successful trajectories, but it does not
necessarily capture conditions that distinguish successful from failed executions.
SkillRSI therefore uses a second prompt to propose short behavioral rules from contrasts between
the two groups.

\begin{figure*}[t]
\begin{tcolorbox}[
    colframe = gray,
    colback = gray!5!white,
    coltitle = white,
    coltext = black,
    fonttitle = \bfseries,
    title = {Rule proposal (mining)},
    boxrule = 0.5pt,
    arc = 2mm,
    width = \textwidth,
    left = 7pt,
    right = 7pt,
    top = 6pt,
    bottom = 6pt
]
\fontsize{10pt}{11.5pt}\selectfont

You are a trajectory analyst studying why agents succeed or fail in an interactive text environment.

You are given successful and failed training rollouts from the \textbf{same task family}.
Each rollout contains its actions, observations, and an \texttt{OUTCOME} field.

Your goal is to identify concise behavioral rules that could be followed by a future agent.

\textbf{Requirements:}

\begin{itemize}
    \item Propose at most 6 short imperative \textbf{RULES}.
    \item Each rule should plausibly explain a behavioral difference between successful and failed rollouts.
    \item Use both the rollout actions and the \texttt{OUTCOME} information when proposing rules.
    \item Every rule must be checkable using only the actions and observations shown in a rollout.
    \item Do not restate the task goal.
    \item Avoid generic advice that is not grounded in observable behavior.
\end{itemize}

Return the result as a JSON list of strings.

\end{tcolorbox}
\caption{Rule proposal prompt. Successful and failed trajectories of the same task family are shown
together. The proposed rules are not used directly; they are retained only after the independent
verification step in Figure~\ref{fig:prompt-judge}.}
\label{fig:prompt-rule}
\end{figure*}

\paragraph{Rule verification.}
Because the proposed rules are generated by an LLM, SkillRSI evaluates them independently on
additional trajectories. The verifier judges only whether the observed behavior follows a rule,
without using the trajectory's final success or failure as evidence.

\begin{figure*}[t]
\begin{tcolorbox}[
    colframe = gray,
    colback = gray!5!white,
    coltitle = white,
    coltext = black,
    fonttitle = \bfseries,
    title = {Rule verification (mining)},
    boxrule = 0.5pt,
    arc = 2mm,
    width = \textwidth,
    left = 7pt,
    right = 7pt,
    top = 6pt,
    bottom = 6pt
]
\fontsize{10pt}{11.5pt}\selectfont

You are an impartial verifier of behavioral rules for trajectories in an interactive text environment.

You are given one rollout and a set of candidate \textbf{RULES}.

For each rule, determine whether the rollout:

\begin{itemize}
    \item \texttt{follows}: the relevant situation occurs and the rollout obeys the rule;
    \item \texttt{violates}: the relevant situation occurs and the rollout contradicts the rule;
    \item \texttt{na}: the situation described by the rule never arises in this rollout.
\end{itemize}

Judge using \textbf{only the actions and observations shown in the rollout}.
Ignore whether the task ultimately succeeded or failed.

Return JSON in the following form:

\texttt{\{"R1": "...", "R2": "...", ...\}}

\end{tcolorbox}
\caption{Rule verification prompt. Each candidate rule is evaluated independently on held-out
trajectories. SkillRSI retains a rule only when following versus violating it is associated with a
sufficient difference in observed outcomes.}
\label{fig:prompt-judge}
\end{figure*}

\paragraph{Slot binding at inference time.}
After routing a test task to a prefab, SkillRSI performs a single lightweight LLM call to instantiate
the task-specific arguments of the procedure. The binder is intentionally restricted to copying
values from the task description rather than generating new entities.

\begin{figure*}[t]
\begin{tcolorbox}[
    colframe = gray,
    colback = gray!5!white,
    coltitle = white,
    coltext = black,
    fonttitle = \bfseries,
    title = {Slot binding (inference)},
    boxrule = 0.5pt,
    arc = 2mm,
    width = \textwidth,
    left = 7pt,
    right = 7pt,
    top = 6pt,
    bottom = 6pt
]
\fontsize{10pt}{11.5pt}\selectfont

You are a slot-binding assistant that instantiates a reusable procedure for one concrete task.

You are given:
\begin{itemize}
    \item the task description;
    \item the placeholders used by the selected procedure;
    \item a short description of the role of each placeholder.
\end{itemize}

Fill each placeholder using \textbf{only information explicitly present in the task description}.
Copy object names and other task entities exactly as written.

If the task description does not determine the value of a placeholder, return \texttt{null}.
Do not infer or invent missing values.

Return JSON in the following form:

\texttt{\{placeholder: value, ...\}}

\end{tcolorbox}
\caption{Slot-binding prompt. This is the only LLM-based compilation call used at inference time:
the slots of the selected prefab are instantiated directly from the test-task description before the
prefab is passed to the execution agent.}
\label{fig:prompt-slot}
\end{figure*}

\section{Case study: buying a pair of petite wide-leg pants in WebShop}
\label{app:case-webshop}

\begin{tcolorbox}[
  colback=gray!5,
  colframe=gray!60,
  title={\textbf{Case Study}: \emph{Find me wide leg, machine wash women's pants with color: chambray stripes, and size: small petite, and price lower than 60.00 dollars} (WebShop, session 7097)},
  fonttitle=\small,
  breakable,
  boxrule=0.5pt,
  arc=2pt,
  left=6pt, right=6pt, top=4pt, bottom=4pt
]

\small

\textbf{Step 1: Routing.} The task text is matched against the flat table of task families. WebShop is a
single-family benchmark, so routing returns that family's prefab directly; no retrieval over a skill
library and no plan compilation take place. What the agent receives is one procedure, the mined
location priors, and three worked purchases from training instances.

\medskip
\textbf{Step 2: The routed prefab} (abridged; mined from the training rollouts, never task-specific):

\begin{enumerate}[leftmargin=1.5em,itemsep=0pt]
\item \texttt{search[<keywords>]} using relevant terms from the query.
\item If results appear, scan the list and \texttt{click[<product id>]} for the most relevant product.
\item If no matching product is found \emph{or the clicked product is incorrect}, \texttt{click[Back to Search]} and refine.
\item On the product page, identify all required options (colour, size) from the query.
\item For each required option, \texttt{click[<option value>]} exactly as displayed.
\setcounter{enumi}{8}
\item Once satisfied with the product and options, \texttt{click[Buy Now]}.
\end{enumerate}

\medskip
\textbf{Step 3: Execution.} Five actions, no backtracking:

\begin{enumerate}[leftmargin=1.5em,itemsep=1pt]
\item \texttt{search[wide leg machine wash women's pants chambray stripes small petite under 60]} \textcolor{green!60!black}{\checkmark}
\item \texttt{click[B01DBAYRRC]} --- the goal product, taken from the first result list. \textcolor{green!60!black}{\checkmark}
\item \texttt{click[small petite]} \textcolor{green!60!black}{\checkmark}
\item \texttt{click[chambray stripes]} \textcolor{green!60!black}{\checkmark}
\item \texttt{click[Buy Now]} \textcolor{green!60!black}{\checkmark} \textbf{Reward $1.00$ in 5 steps.}
\end{enumerate}

\medskip
\textbf{Comparison.} All three baselines score $0.00$ on this session and all three exhaust the 30-step
budget without buying anything.

\begin{itemize}[leftmargin=1.5em,itemsep=1pt]
\item \textbf{ReAct} issues six different searches for the same query, rewording it each time
(``\texttt{...under \$60}'', ``\texttt{chambray stripe petite pants}'', ``\texttt{"chambray stripe" wide leg pants}''),
opens two wrong products, and returns to the search box after each.
\item \textbf{ReAct + Skills} behaves the same way with the retrieved documents in context: five searches,
four products opened, \texttt{click[Back to Search]} after every one.
\item \textbf{SkillNet} opens the right product page once (\texttt{B08JVMV64R} is not the goal, but the
listing containing the goal was on screen), then leaves it to inspect \texttt{Description} and
\texttt{< Prev}, returns to search, and never comes back.
\end{itemize}

The difference is not knowledge of the domain --- every method can read the same product pages --- but a
commitment rule. The prefab's step 2 says to click the most relevant product \emph{from the results
already on screen}, and its step 3 permits a new search only when the chosen product turns out to be
wrong. The baselines keep rewriting the query instead of opening a candidate and checking it. This
is the single largest per-session gap in the benchmark: eight of the two hundred sessions have SkillRSI at $1.00$ with all three baselines at $0.00$, and every one of them has this shape.

\end{tcolorbox}

\section{Failure Analysis}
\label{app:failure}

\paragraph{An action form the environment never accepts.}
ALFWorld's grammar has \texttt{move \{obj\} to \{recep\}} and no \texttt{put}. Across $600$ mining rollouts, \texttt{put} was issued and rejected every single time; it accounts for $56\%$ of all rejected actions, and $303$ of the $357$ successful rollouts ($85\%$) tried it at least once before recovering. This is why mining the failed rollouts adds $+10.0$ points on ALFWorld when it is the only thing injected and $+0.5$ on top of the procedure: the successful rollouts already teach the same fact positively, by using \texttt{move}.

\paragraph{Refusing to act.}
On WebShop, Qwen3-235B under SkillNet emits prose where an action belongs --- ``(No valid action can be taken; no product meets all requirements.)'' --- for $45.3\%$ of its actions, against $1.2\%$ for DeepSeek-V3.2, and repeats it until the step limit. Under the routed procedure the rate falls to $11.0\%$, the limit is reached by $21.0\%$ of episodes instead of $52.0\%$, and $80.0\%$ of episodes reach a purchase instead of $52.5\%$. Most of that model's WebShop gain is the procedure pinning the action form, not a better shopping policy, and the cell should be read that way.

\paragraph{Searching instead of committing.}
The largest per-session gaps on WebShop share one shape: the baselines rewrite the query instead of opening a candidate. On the eight sessions where the routed procedure scores $1.00$ and all three baselines score $0.00$, each baseline issues five or six different searches for the same request and exhausts its budget without a purchase. Appendix~\ref{app:case-webshop} traces one of them action by action.

\end{document}